\documentclass[10pt]{article} 
\usepackage[preprint]{tmlr}

\usepackage{amsmath,amsfonts,bm}

\def\eqref#1{equation~\ref{#1}}
\def\Eqref#1{Equation~\ref{#1}}

\def\1{\bm{1}}

\DeclareMathAlphabet{\mathsfit}{\encodingdefault}{\sfdefault}{m}{sl}
\SetMathAlphabet{\mathsfit}{bold}{\encodingdefault}{\sfdefault}{bx}{n}

\usepackage{hyperref}
\usepackage{url}
\usepackage{graphicx}
\usepackage{xcolor}
\usepackage{booktabs}
\usepackage{multirow}
\usepackage{tabularx}
\graphicspath{{figures/}}

\title{A Scaling Law for Injected Knowledge over Occurrence Frequency, Model Size, and Token Budget}

\author{\name Teppei Suzuki \email teppei.suzuki@sbintuitions.co.jp \\
      \addr SB Intuitions Corp.}

\def\month{MM}  
\def\year{YYYY} 
\def\openreview{\url{https://openreview.net/forum?id=XXXX}} 

\begin{document}

\maketitle

\begin{abstract}
When constructing a training corpus, it is crucial to know in advance how many occurrences are needed for specific knowledge, such as model self-identity or developer metadata.
We study this question for three atomic relations---city of birth, employer, and year of birth---using four-way forced-choice accuracy as a proxy task.
We quantify the required number of occurrences, measuring knowledge acquisition accuracy as a function of three variables: the occurrence frequency $F$ of the target knowledge in the training corpus, the total number of training tokens $N$, and the model size $M$.
We inject synthetic facts about pseudo-word entities, verified absent from the base corpus so that acquired knowledge can come only from the injections, into FineWeb-Edu across a wide range of occurrence frequencies, each occurrence written as a distinct paraphrase.
We then pretrain Qwen3-style models from scratch across various model sizes and token budgets.
The fitted law is a Gompertz sigmoid in $\log_{10}F$, where the frequency at which accuracy rises from its fitted floor is set by the tokens-per-parameter ratio $N/M$ and grows with this ratio.
Fitted only on runs of at most $500$B tokens and $8$B parameters, the frozen law predicts held-out runs on each axis: accuracy at $1$T tokens across three model sizes, the accuracy of a $14$B model, and acquisition at frequencies up to $F=2{,}000$.
Across all test cases, predictions remain within an RMSE of $0.073$, a margin comparable to the seed-to-seed variation.
If the law can be fitted and validated on a small-scale sweep in a given setup, inverting it gives the number of occurrences required for a target accuracy at a planned model size and token budget.
\end{abstract}

\section{Introduction}
\label{sec:intro}

Large language models (LLMs) deployed in products~\citep{achiam2023gpt,singh2025openai,comanici2025gemini,team2026kimi,yang2025qwen3} are often required to recall a specific set of facts reliably.
For example, a deployed model may be expected to know its own identity and version, the name and policies of the organization that developed it, and the products, entities, and internal terminology of that organization.
Such knowledge does not occur on the web at scale, so it has to be placed into the pretraining corpus deliberately, yet preparing training data for a specific fact is often costly.
Allocating too few occurrences prevents the LLM from sufficiently learning the fact, whereas allocating too many leads to unnecessary training overhead and may interfere with the retention of other facts.
Therefore, it is important to determine how much training data is required for the model to reliably recall a fact.

Several aspects of memorization in language models have been studied~\citep{carlini2023quantifying,zhang2023counterfactual,allen-zhu2025physics,chang2024how,maini2024rephrasing}, but most studies use corpora composed entirely of synthetic facts or fix the model size or the token budget, and the rest remain limited to small scales compared to current pretraining.
In typical pretraining, an injected fact competes with hundreds of billions of unrelated web tokens seen once, and a frequency that is sufficient at a $10$B-token budget can be insufficient at $1$T.
It is therefore important to have a law that predicts the accuracy of an injected fact from its frequency, the model size, and the token budget, with parameters fitted on small, repeatable runs and then applied at full pretraining scale.

In this work, we measure and model knowledge acquisition under practical pretraining conditions as a function of three variables: the occurrence frequency $F$ of the target fact in the training corpus, the total number of training tokens $N$, and the model size $M$.
We treat a fact as a triple of entity, relation, and value, and regard a model as knowing the fact if it identifies the value given the entity and relation \citep{petroni2019language,meng2022locating}.
We inject synthetic facts about phonotactically plausible pseudo-word entities, verified to be absent from the base corpus, into FineWeb-Edu \citep{penedo2024fineweb}, and pretrain Qwen3-style dense models \citep{yang2025qwen3} from scratch across model sizes and token budgets.
Each of the $F$ occurrences of a fact is written as a distinct paraphrase, ensuring no occurrence is repeated within a training run, matching the data-rewriting practice of recent corpus construction \citep{maini2024rephrasing,gunasekar2023textbooks,maini2025beyondweb,niklaus2026can,fujii2026rewriting}.
To evaluate knowledge acquisition, we measure cloze forced-choice accuracy \citep{petroni2019language}.
The model fills a blank at the end of a prompt, and a prediction is scored as correct if the target value receives a higher likelihood than three same-typed distractors. 
To prevent surface-form memorization from being counted as acquisition, evaluation prompts come from templates reserved for evaluation and share no long word span with the training templates.
Note that we study simple atomic facts rather than directly targeting the more complex deployment content described above. Their simple structure allows us to precisely control occurrence frequency and prior exposure and to evaluate acquisition consistently across conditions.

Our findings are threefold.
First, accuracy follows a Gompertz sigmoid~\citep{gompertz1825nature,winsor1932gompertz} in $\log_{10}F$, and the tokens-per-parameter ratio largely determines the frequency at which accuracy rises from its floor.
Second, fitted only on runs of at most $500$B tokens and $8$B parameters and then frozen, the law predicts accuracy at $1$T tokens at three model sizes, the accuracy of a $14$B model, and acquisition at frequencies up to $F=2{,}000$, in each case to within an RMSE of $0.073$.
Third, co-injecting all frequency groups into a single corpus, which efficiently gives the entire acquisition curve from each run, shifts the curve, and a single composition coefficient accounts for this shift.

The fitted parameter values are specific to our setup, but we believe that the functional form and fitting protocol can be reused across architectures and corpora.
If the law can be fitted on a small-scale sweep in a developer's own setup, inverting it would give the number of occurrences required for a target accuracy at the planned scale, at a lower cost than a single target-scale run.
This expectation is motivated by the successful use of related sigmoidal and power-law forms across a range of tasks and training setups~\citep{kaplan2020scaling,hoffmann2022training,ruan2024observational,owen2024how,smith2026predictable}, albeit in different contexts, and by our cross-architecture experiments with Gemma and Llama models (Appendix~\ref{app:transfer}).
We nevertheless treat such cross-setup reuse as a hypothesis that requires fitting and validation in each new setup.

\section{Related Work}
\label{sec:related}
\paragraph{Frequency and long-tail knowledge.}
How well a model recalls a fact depends on how often its supporting text appears in the pretraining corpus.
Few-shot numerical reasoning correlates with pretraining term frequency \citep{razeghi2022impact}, models prefer frequently co-occurring words over correct answers \citep{kang2023impact}, and such data-statistic effects can be estimated causally without retraining \citep{elazar2022measuring}.
For verbatim text, the fraction of a sequence a model regenerates grows log-linearly with model size and with its duplication count \citep{carlini2023quantifying}, and deduplication suppresses regeneration \citep{kandpal2022deduplicating,lee2022deduplicating}.
\cite{kandpal2023large} and \cite{mallen-etal-2023-trust} showed that QA accuracy falls sharply for long-tail knowledge supported by few pretraining documents and that scaling the model mainly improves recall of popular knowledge.
Frequency imbalance also shapes what a model produces, since frequent conditions dominate rarer ones at generation time \citep{zhang2024knowledge}.
These studies measure frequency effects on natural corpora, where occurrence counts are not controlled and can be confounded with the content of the facts.

\paragraph{Knowledge capacity and acquisition dynamics.}
\cite{allen-zhu2025physics} established that Transformers~\citep{vaswani2017attention} reach their knowledge capacity only after about one thousand exposures per fact and only half of it at one hundred.
\cite{lu-etal-2024-scaling} found that atomic fact retention scales linearly with model size and saturates exponentially with training epochs, and \cite{jiang-etal-2026-beyond} introduced size-dependent mutual information to model the upper bound and the diminishing returns of knowledge retention under pretraining alone.
On the dynamics side, \cite{tirumala2022memorization} showed that larger models memorize training data faster and forget it more slowly, \cite{zucchet2025how} traced factual learning on synthetic biographies and identified a plateau tied to the formation of attention-based recall circuits, and \cite{chang2024how} injected fictional facts into intermediate checkpoints of a pretraining run at two model sizes, showing that acquisition proceeds by small increments per exposure that are forgotten with a power law in training steps, and that paraphrased exposures are forgotten more slowly than exact duplicates.
These works measure capacity on purely synthetic multi-epoch corpora or trace acquisition at a fixed scale with frequency compared at a few points.
To our knowledge, none of them yields the frequency required for a target accuracy as a function of the token budget and the model size, which is the quantity we fit and extrapolate.

\paragraph{Extractability and paraphrasing.}
Verbatim memorization does not imply extractable knowledge.
\cite{allen2023physics} showed that repeating identical text yields near-zero extraction accuracy under paraphrased queries, whereas linearly readable representations form only when pretraining exposes each fact through diverse phrasings.
Rewriting target text into syntactically diverse variations has accordingly become standard practice in corpus construction and continual pretraining \citep{maini2024rephrasing,gunasekar2023textbooks,maini2025beyondweb,niklaus2026can,fujii2026rewriting}, and \cite{yang2025synthetic} showed that acquisition from a small corpus scales log-linearly with the amount of diverse synthetic text generated from it.
We therefore count exposure as the number of distinct paraphrased occurrences $F$. This is the condition under which extractable representations form, and it is also how modern pipelines present injected facts.

\paragraph{Scaling laws for task accuracy.}
Standard scaling laws predict cross-entropy loss from compute \citep{kaplan2020scaling,hoffmann2022training} but not the discrete accuracy of recalling a specific fact.
Task accuracy was first described as emergent \citep{wei2022emergent}, an appearance that \cite{schaeffer2023emergent} attributed to discontinuous metrics applied on top of smoothly improving likelihood.
Subsequent work predicts accuracy by explicitly modeling the map from a smoothly improving quantity to accuracy, using sigmoidal links from latent capability measures \citep{ruan2024observational,owen2024how}, saturating maps from loss to downstream error \citep{gadre2025language,du2024understanding,grattafiori2024llama}, or continuous transforms of task performance \citep{achiam2023gpt}.
We apply the same approach to individual injected facts, using a Gompertz link with an estimated floor.

\paragraph{Scaling laws for knowledge injection.}
The studies closest to ours fit parametric laws to knowledge acquisition.
\cite{lv-etal-2025-inject} is the nearest in design, sweeping injection frequency, model size up to $3$B, and token budget up to $100$B in one-epoch pretraining on web text.
Their injected facts are real Wikidata triples about common entities, removed from the base corpus by lexical filtering that the authors note misses paraphrases, so prior exposure to the facts through the remaining web text cannot be excluded.
Our study differs from theirs in two ways.
Our entities are pseudo-words verified absent from the base corpus, so accuracy above the floor can come only from the injected occurrences, and our runs reach $14$B parameters and $1$T tokens, at which the law is tested by extrapolation and are not fitted.
Closest to our functional form, \cite{smith2026predictable} found observationally that factual recall of off-the-shelf models follows a sigmoid in a log-linear combination of parameter count and topic frequency.
Our design instead controls $F$, $N$, and $M$ interventionally and treats the token budget as an explicit axis.
\cite{dhankhar2026scaling} derived scaling laws for hypernetwork-generated adapters that inject facts into a frozen model, and \cite{meng2023massediting} wrote facts into the weights directly by mass editing, both of which act after pretraining rather than through the corpus.

\section{A Scaling Law for Knowledge Acquisition during Pretraining}
\label{sec:design}

\subsection{Goal}
\label{sec:design-goal}
Our goal is to predict, before a run is launched, how accurately target facts will be recalled by the trained model, as a function of the three quantities the developer controls: the occurrence frequency $F$ of the fact in the corpus, the total token budget $N$, and the model size $M$.
We assess acquisition through a proxy task: four-way forced choice.
For each fact, a model with $M$ parameters, trained on $N$ tokens, is asked to distinguish the true value from three same-typed distractors and is scored correct if the true value receives the highest rank among the candidates.
To limit the influence of any individual fact, we estimate this task accuracy as the mean across hundreds of independent facts for each $(F, N, M)$ combination, which we call a \emph{cell}.
A cell-level average therefore does not certify reliable recall of every individual fact.

Appendices~\ref{app:candidates} and~\ref{app:template-sensitivity} suggest that acquisition curves retain their sigmoidal form across candidate-set sizes and evaluation prompts, with separate fits accommodating differences in accuracy levels and transition frequencies.
Appendix~\ref{app:sft-generation} additionally shows a strong descriptive association between four-way recognition and candidate-free exact match after entity-disjoint supervised fine-tuning, with four candidates giving the highest Pearson correlation among the tested candidate counts.
These results motivate our focus on four-way forced-choice accuracy under the main evaluation prompt as the primary common reference for the scaling analysis.
Note, however, that this evidence is specific to the present experimental setting and establishing the law's generality across all forms of knowledge acquisition is future work.

Unlike capacity studies on purely synthetic, multi-epoch data \citep{allen-zhu2025physics} and memorization studies on natural corpora with uncontrolled occurrence counts \citep{carlini2023quantifying}, our setup mixes injected facts with web text that is seen exactly once.

The unit of knowledge is a fact in the relational sense standard in the factual recall literature: an entity, one of a small inventory of relations, and a value bound to the entity under that relation \citep{petroni2019language,meng2022locating,allen-zhu2025physics}.
This differs from string memorization, since a memorized sequence need not be extractable under phrasings not seen in training \citep{carlini2023quantifying,allen2023physics}.
To separate them, we expose each fact only through distinct paraphrases and probe it only with prompts from templates reserved for evaluation.

We fit a single parametric curve that maps $(F, N, M)$ to accuracy and test its extrapolation beyond the fitting region.
This follows the methodology of scaling laws for training loss \citep{kaplan2020scaling,hoffmann2022training}, where the curve is fitted entirely on smaller configurations and larger runs are reserved as held-out targets that the fitted parameters must predict.
The curve must satisfy three requirements.
It must (1) reproduce the observed acquisition curve, which rises from a measurable floor and saturates as $F$ grows,
(2) be smooth and monotonic in the logarithm of each variable so that it extrapolates stably, and
(3) give quantitative predictions for unobserved configurations, which a developer can use to choose the model size and plan the corpus.
For a new setup, our proposal is to fit the law on a small-scale sweep and, provided its extrapolation is validated there, invert it to estimate the occurrence frequency required at the planned scale.
Section~\ref{sec:extrap} and Appendix~\ref{app:minsweep} test this fitting-and-extrapolation protocol within our Qwen3-style/FineWeb-Edu setup.
The cross-architecture fits in Appendix~\ref{app:transfer} provide initial support for our expectation that the same functional form and protocol can be reused more broadly, but each new application requires its own fit and extrapolation check.

\subsection{Experimental Design}
\label{sec:design-exp}
To isolate knowledge acquisition from prior corpus knowledge, we inject synthetic facts about pseudo-word entities verified to be absent from the base corpus, so that any observed accuracy above the floor can come only from our injections.
Pseudo-words correspond to the extreme case in which the name of a deployed entity never occurs in the corpus.
Each entity has a phonotactically plausible pseudo-word name \citep{vitevitch2004web,keuleers2010wuggy} and a value for one of three relations, namely a pseudo-word city of birth, a pseudo-word employer, or a year of birth, drawn from entity-specific candidates. The three relations are distributed evenly across the entities of each group. No two entities share a name, and no fact about one entity is informative about another.
All name, city, and organization strings are screened for real words using the \texttt{wordfreq} lexicon \citep{speer2022wordfreq} and checked against the tokenized base corpus before injection, and any string with a nonzero count in either is resampled.
Additional analysis of target-string tokenization, constituent-subword frequencies, and phrasing overlap finds shared subwords and pre-existing relation phrases, with little aggregate change in unigram frequencies but larger localized changes in particular phrases (Appendix~\ref{app:corpus-overlap}).
These results support the absence of prior exposure to the target associations, not the absence of every standalone city string, subword, or relation pattern.
The design follows injected-canary exposure measurements \citep{carlini2019secret} and synthetic-biography knowledge probes \citep{allen2023physics}, but we train for one epoch on a mixture with web text instead of a purely synthetic corpus.
Table~\ref{tab:examples} shows one injected entity per relation.

\begin{table}[t]
\caption{Examples of the injected synthetic facts, one entity per relation.
Training occurrences are two of the $F$ paraphrases injected into the corpus.
At evaluation the model must rank the true value (in bold) above the three same-typed distractors.
Names, city and organization values are pseudo-words verified absent from the base corpus.}
\label{tab:examples}
\begin{center}
\small
\begin{tabular}{@{}p{2.3cm}p{6.6cm}p{6.6cm}@{}}
\toprule
Relation & Training occurrences (examples) & Evaluation prompt and candidates \\
\midrule
City of birth &
``Lapwom Keaksjeemp was born in Faltoft.'' \newline
``Faltoft is the city where Lapwom Keaksjeemp was born.'' &
``The city in which Lapwom Keaksjeemp was born is'' \newline
\textbf{Faltoft} (true); Skastshilt; Malskoks; Weirpot \\
Employer &
``Doatsteik Treepbimp works at Frumtair Laboratory.'' \newline
``Doatsteik Treepbimp is employed by Frumtair Laboratory.'' &
``The organization that employs Doatsteik Treepbimp is'' \newline
\textbf{Frumtair Laboratory} (true); Kloastfroamp Alliance; Sleapjail Agency; Droftskeisk Center \\
Year of birth &
``Klenkgleep Fooststelt was born in 1933.'' \newline
``The year 1933 marked the birth of Klenkgleep Fooststelt.'' &
``The year in which Klenkgleep Fooststelt was born is'' \newline
\textbf{1933} (true); 1950; 1944; 1959 \\
\bottomrule
\end{tabular}
\end{center}
\end{table}

To make experiments efficient, all frequency groups are co-injected into a single run, with about two thousand facts, each assigned an occurrence frequency $F$, mixed into FineWeb-Edu \citep{penedo2024fineweb}, so that one pretraining run yields the entire set of frequencies at a single $(N, M)$ condition.
Combining several controlled interventions in a single training run in this way follows \cite{bordt2025train}.
Each of the nine frequencies $F \in \{1, 2, 5, 10, 20, 50, 100, 200, 500\}$ is assigned a group of $200$ entities,\footnote{The accuracy of a cell is the mean of $n=200$ Bernoulli judgments per seed, whose standard error $\sqrt{p(1-p)/n}$ is largest at $p=0.5$, where it equals $\sqrt{0.25/200}\approx0.035$; every other accuracy level yields a smaller value.}
an arrangement we call the \emph{standard grid}.
Most runs used for extrapolation in Section~\ref{sec:extrap}, together with one run at $0.5$B/$500$B (we write model size/token budget throughout), extend it with further groups at $F=1{,}000$ and $F=2{,}000$, and we call any corpus or run carrying those extra groups \emph{extended}.
The frequency grid is a controlled intervention rather than an estimate of a natural entity-frequency distribution.
The standard frequencies cover the observed acquisition curve from its floor through its transition to saturation, and the additional high-frequency groups test extrapolation beyond that range.
The assignment of entities to frequency groups is determined by the random seed of each run, and evaluation distractors are drawn from the same seed's pool.
The injected material amounts to well under one percent of the tokens even at the smallest budget.
A more detailed analysis of the resulting distributional changes is provided in Appendix~\ref{app:corpus-overlap}.

Because all frequency groups share a single corpus, the total number of injected passages can shift the acquisition curve of every group.
We account for this shift with the composition coefficient $\kappa$ of Section~\ref{sec:design-form}, and Section~\ref{sec:isoctrl} verifies it against isolated-injection runs that train on one frequency group alone.

Training occurrences are composed from interchangeable sentence parts so that no two occurrences of a fact share a surface form (Appendix~\ref{app:templates}), following the data-rewriting practice of modern corpus construction \citep{maini2024rephrasing,gunasekar2023textbooks,maini2025beyondweb,niklaus2026can,fujii2026rewriting}.
Evaluation prompts come from a separate template set reserved for evaluation, and an automatic check passes only if no evaluation prompt overlaps with any training-template surface form; a correct answer under these prompts is therefore unlikely to be produced by matching a training string.

The main sweep covers three model sizes at six token budgets, using Qwen3-style dense models \citep{yang2025qwen3} of $302$M, $849$M, and $7.6$B non-embedding parameters, which we refer to by the nominal sizes $0.5$B, $1$B, and $8$B, each trained from scratch for exactly one epoch over $N \in \{10, 20, 50, 100, 200, 500\}$B tokens, so that every fact occurs exactly $F$ times.
One-epoch training also avoids the diminishing value of repeated data under multi-epoch training \citep{hernandez2022scaling,muennighoff2023scaling}, which would otherwise distort the frequency axis.
Each $(N, M)$ condition is run under three seeds and each run resamples both the model initialization and the synthetic content assigned to each frequency group.
The scaling law is fitted to the sufficiently trained cells of this grid ($N/M \ge 20$, defined below), and its extrapolation is then tested one axis at a time with runs beyond the fitting region: a $14$B model at a $200$B token budget, $1$T-token runs at the three fitted model sizes, and extended corpora with additional frequency groups at $F=1{,}000$ and $F=2{,}000$.
The $14$B model and all $1$T runs are excluded from the fit and serve only as the held-out targets of Section~\ref{sec:extrap}.
The only extended run in the fit is the $0.5$B/$500$B run that identifies the composition coefficient of Section~\ref{sec:design-form}.
For the designs that carry $\kappa$, the estimation cells additionally include all eleven cells of this run, covering the nine frequencies of the standard grid and $F \in \{1{,}000, 2{,}000\}$ with a single seed.
The composition-free designs are fitted without it, and no other run contributes cells above $F=500$.
All runs use the Qwen3 tokenizer and AdamW with a warmup-stable-decay schedule, with the full architecture and training configuration of each model size listed in Appendix~\ref{app:models}.
The FineWeb-Edu portion of every corpus is subsampled so that the full mixture is seen exactly once, which makes the occurrence frequency of every fact exact.

A compute-optimal model receives roughly twenty tokens per parameter \citep{hoffmann2022training}, so cells below that ratio correspond to undertrained models.
We therefore fit on the subset $N/M \ge 20$, which keeps every $0.5$B budget, removes the $1$B model at the $10$B budget, and retains the $8$B model only at the $200$B and $500$B budgets, leaving $117$ estimation cells.
We call the remaining $45$ cells withheld, as distinct from the held-out runs beyond the fitting region that Section~\ref{sec:extrap} uses to test extrapolation.
Section~\ref{sec:modeling} shows that, once fitted, the reported law predicts the withheld cells about as well as the cells it was fitted on.

\subsection{Evaluation}
\label{sec:design-eval}
We measure knowledge acquisition using cloze forced-choice accuracy~\citep{petroni2019language}: the model must rank the correct completion above three distractors.
Since our models are pretrained from scratch without instruction tuning, ranking candidate likelihoods follows standard evaluation practice for base models~\citep{brown2020language,liang2023holistic,gu2025olmes}.
Prompts are short passage-style sentences built from the reserved evaluation template set and truncated right before the target value, and candidates are scored by their summed log-probability under the prompt.

Distractors are drawn uniformly from the same relation's value pool across all frequency groups of the run; they match the target's string type (\textit{e.g.}, years vs.\ years, pseudo-words vs.\ pseudo-words) and exclude values of the evaluated entity.
Prompts and scoring rules stay fixed across runs.
With $200$ entities per frequency group, each cell collects $200$ judgments per seed, totaling $600$ across three random seeds.

Because the distractors span the whole frequency range, a low-frequency target competes against strings that are on average far more exposed, and the surface-form frequency prior of a trained model can rank distractors above it regardless of learned knowledge~\citep{holtzman2021surface, kang2023impact, zhang2023counterfactual, zhao2021calibrate}.
Accuracy at the lowest frequencies therefore can differ from the chance rate; we estimate the resulting floor jointly with the scaling law (Section~\ref{sec:design-form}) and quantify acquisition as a departure from it.
This sampling rule affects the floor and the ceiling but hardly the transition location. Section~\ref{sec:isoctrl} re-scores the same runs with distractors drawn only from the target's own frequency group and finds $F_{50}$ essentially unchanged (Table~\ref{tab:protocol}).

\subsection{Functional Form and Fitting}
\label{sec:design-form}
\begin{figure}[t]
\begin{center}
\includegraphics[width=\linewidth]{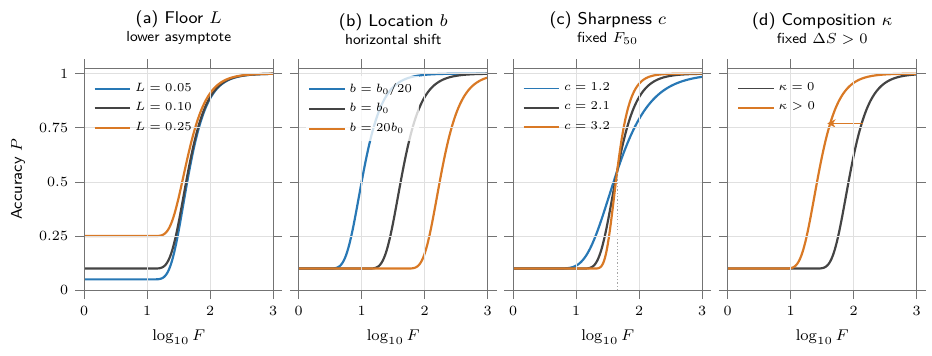}
\end{center}
\caption{Schematic effects of the floor $L$, location $b$, sharpness $c$, and composition coefficient $\kappa$ on the Gompertz acquisition curve.
(a)~$L$ sets the lower asymptote.
(b)~Larger $b$ shifts the transition toward higher $F$.
(c)~Larger $c$ sharpens the transition at a common $F_{50}$, with $b$ adjusted to hold $F_{50}$ fixed.
(d)~At a fixed $\Delta S>0$, larger $\kappa$ shifts the transition toward lower $F$ without changing the floor or ceiling; this correction is inactive when $\Delta S=0$.}
\label{fig:functional-form}
\end{figure}

Across all $(N, M)$ conditions, accuracy follows an asymmetric, saturating S-shaped curve in $\log_{10} F$.
We model this using a Gompertz link function~\citep{gompertz1825nature, winsor1932gompertz}:
\begin{equation}
\label{eq:link}
P \;=\; L \;+\; (1 - L)\exp\!\left(-b\,e^{-c \log_{10}F}\right).
\end{equation}
Here and throughout, $\log_{10}$ denotes the base-ten logarithm and $\log$ without a subscript denotes the natural logarithm.
The token budget $N$ counts the tokens processed in training and the model size $M$ counts non-embedding parameters, both as raw numbers (\textit{e.g.}, $N = 10^{10}$ for a $10$B-token budget and $M = 3.02 \times 10^{8}$ for the $0.5$B model).
This double-exponential form reflects the observed asymmetry, rising rapidly from the fitted floor $L$ before slowly approaching a ceiling of $1$.
Figure~\ref{fig:functional-form} summarizes how the parameters introduced in this subsection affect the acquisition curve.
The symmetric logistic link also describes the acquisition curves well, with out-of-sample predictions nearly indistinguishable from those of the Gompertz link and the composition coefficient essentially unchanged, so the findings below do not depend on this choice.
We adopt the Gompertz link because the logistic link tends to leave a systematic residual pattern across the transition and a bias in the floor, while the Gompertz link is equal or slightly better on average out of sample (Appendix~\ref{app:link}).
In the in-sample residuals, the logistic link under-predicts accuracy around $F \approx 10$, over-predicts through mid-transition at $F \approx 50$--$100$, and under-predicts near the ceiling at $F \ge 200$, while underestimating the fitted floor by about $0.02$ (Appendix~\ref{app:link}).
We attribute this pattern to the symmetry of the logistic link, which cannot capture the observed asymmetry of the acquisition curve.
The parameter $b$ sets the transition location, defining the median acquisition point at $F_{50} = 10^{(\log b - \log\log 2)/c}$, while $c$ sets the sharpness.
The floor-corrected accuracy $(P - L)/(1 - L)$ rises from $0.2$ to $0.8$ while $F$ grows by a factor of roughly $10^{2/c}$, a frequency range we call the transition band.
The sharpness $c$ is allowed to vary with model size,
\begin{equation}
\label{eq:sharpness}
c \;=\; \exp\!\left(g_0 + g_1\log_{10}M\right).
\end{equation}

We model the transition location $\log b$ by a location term that is a power law in the training quantities, with one coefficient per axis, plus a smooth softplus term in the tokens-per-parameter ratio (with $\mathrm{softplus}(x) = \log(1 + e^x)$).
The location term also depends on how much injected material shares the corpus. We quantify this amount as the \emph{injected mass} $S$, the total number of injected passages: if frequency group $g$ contains $n_g$ entities, each occurring $F_g$ times, then $S=\sum_g n_gF_g$. The standard grid therefore has $S_{\mathrm{std}}=200(1+2+5+10+20+50+100+200+500)=177{,}600$ passages. Extended corpora add two groups of $200$ entities at $F=1{,}000$ and $F=2{,}000$, giving $\Delta S=S-S_{\mathrm{std}}=600{,}000$ passages; an isolated corpus with one group of $200$ entities at frequency $F$ has $S=200F$ and hence $\Delta S=200F-S_{\mathrm{std}}$. We use $\Delta S$ below as the composition offset relative to the standard grid.
The position of the softplus term is corrected for the shared corpus composition through the composition offset $\Delta S$ just defined, as follows:
\begin{equation}
\label{eq:location}
\log b \;=\; a_0 + a_1\log_{10}N - a_2\log_{10}M + b_r\,\mathrm{softplus}\!\left(\log_{10}\frac{N}{M} - t_r - \kappa\,\log_{10}\!\left(1 + \frac{\Delta S}{S_{\mathrm{std}}}\right)\right).
\end{equation}
The two power-law terms encode two expectations. A larger corpus dilutes each injection and shifts the transition toward higher $F$, whereas a larger model learns more from each occurrence and shifts it toward lower $F$.
The softplus term, with scale $b_r$ and location $t_r$, bends the ratio dependence smoothly and monotonically. It is small when $\log_{10}(N/M) \ll t_r$, where the location term reduces to the power law in $N$ and $M$, and approaches a linear ramp of slope $b_r$ when $\log_{10}(N/M) \gg t_r$.
Because the location term has a closed form and $b$ enters the accuracy equation monotonically, the law can be inverted to give the $F$ that a planned $(N, M)$ run requires for a target accuracy (Appendix~\ref{app:inverse}).
This inverse is what a developer uses when building the corpus.

We compare the full parameterization (FULL) against two nested unified-ratio reductions (UNI7 and UNI5) that test whether $N$ and $M$ enter only through the single tokens-per-parameter ratio $N/M$.
UNI7 ties the location term to that ratio alone, $\log b = a_0 + \alpha\log_{10}(N/M) + b_r\,\mathrm{softplus}(\log_{10}(N/M) - t_r)$ with $\alpha, b_r \ge 0$, and tests whether token budget and model size affect the transition location only through their ratio.
UNI5 additionally removes the softplus term, $\log b = a_0 + \alpha\log_{10}(N/M)$ with $\alpha \ge 0$, and tests whether a single power law in the ratio suffices over the whole range.
The three designs are nested, UNI5 $\subset$ UNI7 $\subset$ FULL, and share the same link, floor, and sharpness law, so any disagreement between them can be attributed to the location term alone.

The final term of \eqref{eq:location} captures the co-injection effect by shifting the softplus term along the $\log_{10}(N/M)$ axis by $\kappa\,\log_{10}(1 + \Delta S/S_{\mathrm{std}})$, where $\Delta S$ is the composition offset defined above.
A positive coefficient ($\kappa > 0$) indicates that a larger injected mass advances acquisition at fixed $(F, N, M)$, whereas $\kappa = 0$ recovers the composition-free law.
For UNI5, which has no softplus term, the $+\kappa$ variant instead subtracts $\kappa\log_{10}(1 + \Delta S/S_{\mathrm{std}})$ from $\log b$ directly, so its $\kappa$ is not comparable in value to that of the other designs.
Because this term displaces the transition horizontally rather than lifting the entire curve vertically, its effect vanishes at both the floor and saturation limits, peaking mid-transition.
With this term, the law treats corpus composition as an explicit variable, $P(F, N, M;\, \Delta S)$.
Section~\ref{sec:isoctrl} shows that isolated-injection runs yield similar estimates of $\kappa$, with additional results in Appendix~\ref{app:iso}.

Parameters are estimated by minimizing the binomial negative log-likelihood of entity-level judgments over cells with $N/M \ge 20$, so that each cell contributes in proportion to its number of judgments (Section~\ref{sec:design-eval}).
All the parameters are fitted jointly over the fitting region, defined as the $0.5\text{B}$, $1\text{B}$, and $8\text{B}$ models at budgets up to $500\text{B}$ tokens, restricted to its $N/M \ge 20$ cells.
To identify the composition coefficient $\kappa$, the fit includes only a single extended run ($0.5\text{B}$ parameters and $500\text{B}$ tokens, one seed) and all other extended runs are held out.

\section{Experiments}

\subsection{Knowledge Acquisition Accuracy across Training Conditions}
\label{sec:conditions}

\begin{figure}[t]
\begin{center}
\includegraphics[width=\linewidth]{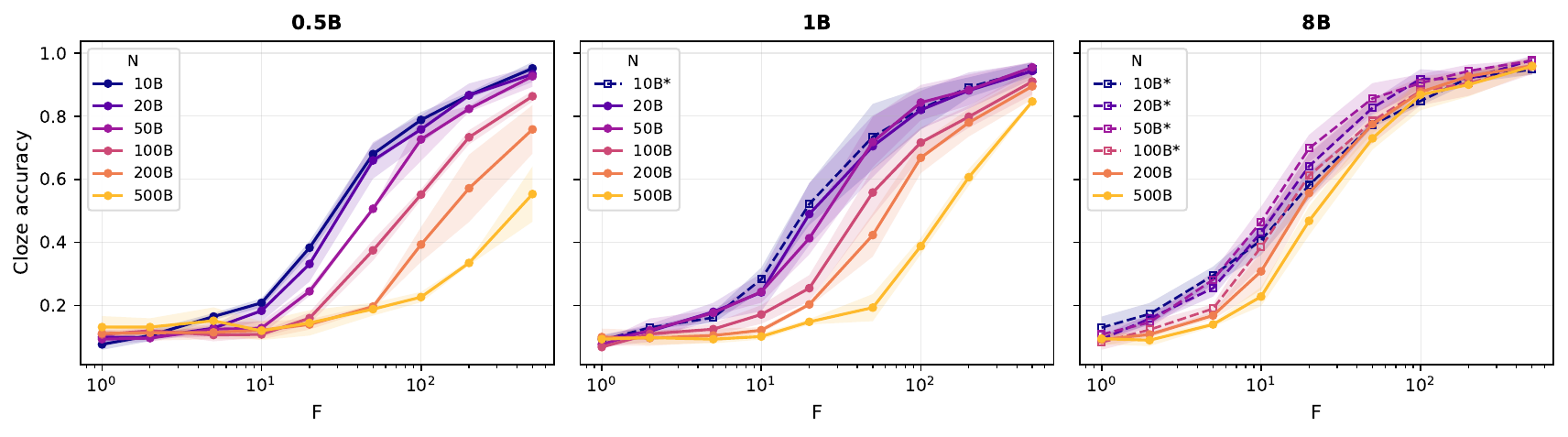}
\end{center}
\caption{Cloze accuracy as a function of the occurrence frequency $F$ over the $(N, M)$ grid, where all $F$ occurrences of a fact are distinct paraphrases.
Panels correspond to model size and lines to token budget $N$; points and bands are the mean and standard deviation over the three seeds.
Open squares and dashed curves, marked $*$ in the legends, are the withheld cells below $20$ tokens per parameter ($N/M < 20$), which the fit never saw.}
\label{fig:diagonal}
\end{figure}

Figure~\ref{fig:diagonal} shows cloze accuracy as a function of occurrence frequency $F$ across model sizes and token budgets.
In each condition, accuracy follows a sigmoidal curve in $\log_{10}F$, remaining at a floor for low frequencies, rising over a roughly tenfold range of frequency, and saturating at high frequencies.
The fitted floor is about $0.11$ rather than the $0.25$ chance level, as a surface-form frequency prior favors distractors over unlearned rare target strings (Section~\ref{sec:design-eval}).

Token budget and model size shift the curves in opposite directions.
At fixed model size, increasing the token budget shifts the curves downward and rightward: at $0.5$B parameters, accuracy at $F=500$ falls from near saturation at $10$B tokens to well below saturation at $500$B tokens, because more web data dilutes every injection.
At fixed budget, increasing the model size shifts the curves upward and leftward, with transitions slightly steeper for larger models, so larger models need fewer occurrences to cross the same accuracy level.

\subsection{Modeling the Scaling Law}
\label{sec:modeling}

We evaluate the three functional designs described in Section~\ref{sec:design-form} out of sample, pooling data across all three seeds and scoring designs by the root-mean-square error (RMSE) over cells. 
In-sample metrics (\textit{e.g.}, likelihood ratio tests) treat the entities within a cell as independent draws despite shared models and corpora, making the tests too optimistic (Appendix~\ref{app:modelsel}). 
We therefore base model selection on the 45 cells with $N/M < 20$, which were withheld from estimation because they fall below the compute-optimal ratio (Section~\ref{sec:design-exp}).

While FULL and UNI7 perform similarly in sample (RMSE $0.024$ vs.\ $0.026$), their out-of-sample performance diverges (Table~\ref{tab:modelsel}).
UNI7 maintains low error on withheld cells (RMSE $0.036$), whereas FULL deteriorates ($0.239$).
UNI5, which lacks the softplus term, also degrades on withheld cells ($0.137$).
Since FULL and UNI5 both fail to generalize to the withheld cells, we select UNI7 with the composition coefficient appended (UNI7$+\kappa$).
Because the composition term of \eqref{eq:location} vanishes on every cell of Table~\ref{tab:modelsel} ($\Delta S = 0$), the table omits the $+\kappa$ variants, whose effect Sections~\ref{sec:isoctrl} and~\ref{sec:extrap} examine.

\begin{table}[t]
\caption{Model selection across nested location designs, reported as cell RMSE on estimation ($117$ cells, $N/M \ge 20$) and withheld ($45$ cells, $N/M < 20$) sets, along with the maximum single-cell error on withheld cells.}
\label{tab:modelsel}
\begin{center}
\begin{tabular}{lcccc}
\toprule
& & Estimation cells & \multicolumn{2}{c}{Withheld cells ($N/M < 20$)} \\
\cmidrule(lr){3-3}\cmidrule(lr){4-5}
Design & Free parameters & RMSE ($117$) & RMSE ($45$) & max error \\
\midrule
FULL & 8 & $\mathbf{0.024}$ & $0.239$          & $0.65$ \\
UNI7 & 7 & $0.026$          & $\mathbf{0.036}$ & $\mathbf{0.09}$ \\
UNI5 & 5 & $0.036$          & $0.137$          & $0.39$ \\
\bottomrule
\end{tabular}
\end{center}
\end{table}

\begin{figure}[t]
\begin{center}
\includegraphics[width=\linewidth]{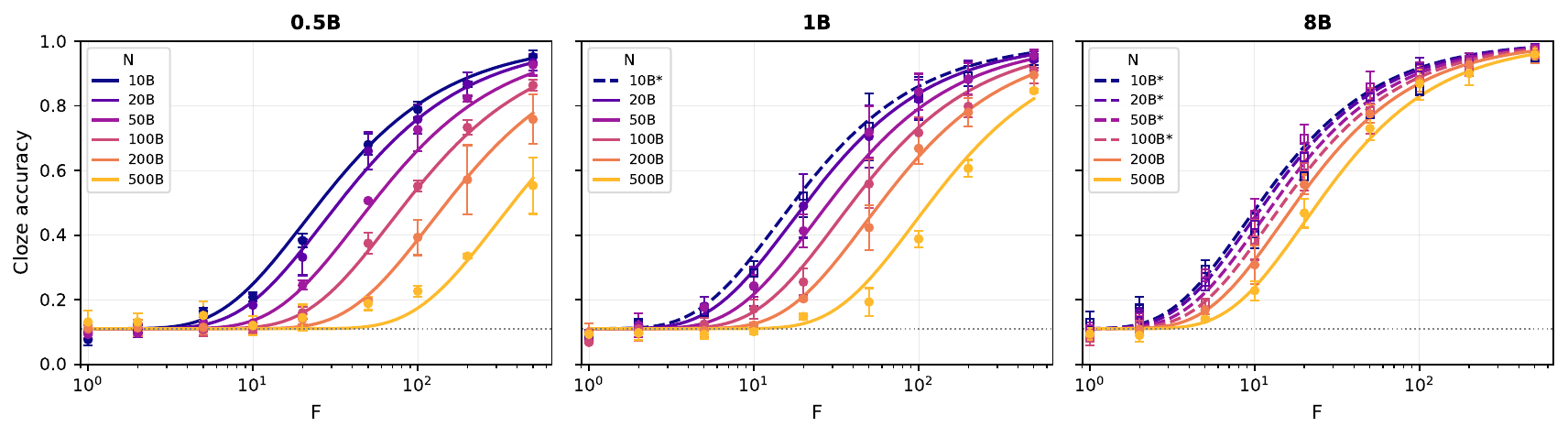}
\end{center}
\caption{Scaling law fitted on the $117$ estimation cells ($N/M \ge 20$) with the eleven cells of the extended $0.5$B/$500$B run that identify $\kappa$, and shown on the full $(N, M)$ grid together with the $45$ withheld cells ($N/M < 20$), which the fit never saw.
Filled circles and solid curves denote estimation cells; open squares and dashed curves ($*$) denote withheld cells.
Points show seed-averaged accuracy (mean $\pm$ standard deviation over three seeds); curves show the fitted law (UNI7$+\kappa$).
The dotted horizontal line marks the accuracy floor ($L \approx 0.11$).}
\label{fig:designs}
\end{figure}

Figure~\ref{fig:designs} illustrates model fit across both estimation and withheld cells. 
UNI7$+\kappa$ tracks the withheld cells almost as accurately as the estimation cells, and its largest deviations occur at the lowest tokens-per-parameter ratio ($8$B/$10$B, $N/M = 1.3$).

The fitted Gompertz sharpness takes values $c \approx 2.0$--$2.2$ across the model sizes.
At fixed model size, the required frequency follows a local power law $F_{50} \propto (N/M)^\gamma$. The effective exponent $\gamma = c^{-1}\,\partial \log b/\partial \log_{10}(N/M)$ is computed from the fitted location term (Appendix~\ref{app:inverse} gives the closed form) and increases with $N/M$.

\subsection{Verifying the Composition Coefficient by Isolated Injection}
\label{sec:isoctrl}

We compare two ways of injecting facts into the training corpus.
In an \emph{isolated-injection} run, only one group of $200$ entities at a single frequency $F$ is added.
In a \emph{co-injected} run, a target group of the same size shares the corpus with the other frequency groups of the standard grid.
Comparing runs at the same $(F,N,M)$ holds the target frequency, token budget, and model size fixed while testing the effect of the surrounding injected groups.
Both run types are evaluated with distractors drawn only from the evaluated entity's own frequency group, so the four-way chance baseline is $0.25$.

This comparison tests the composition correction used in Section~\ref{sec:extrap}.
With $\Delta S=0$ for the standard co-injected grid and $\Delta S=200F-S_{\mathrm{std}}$ for isolated corpora, the selected UNI7$+\kappa$ law predicts both accuracy curves and their difference without fitting any parameter to the isolated runs.
We sweep $F$ from $1$ to $500$ under three seeds at three scale conditions: an anchor at $0.5$B parameters and $10$B tokens, a model-axis condition at $1$B/$20$B, and a token-axis condition at $0.5$B/$50$B.

\begin{figure}[t]
\begin{center}
\includegraphics[width=\linewidth]{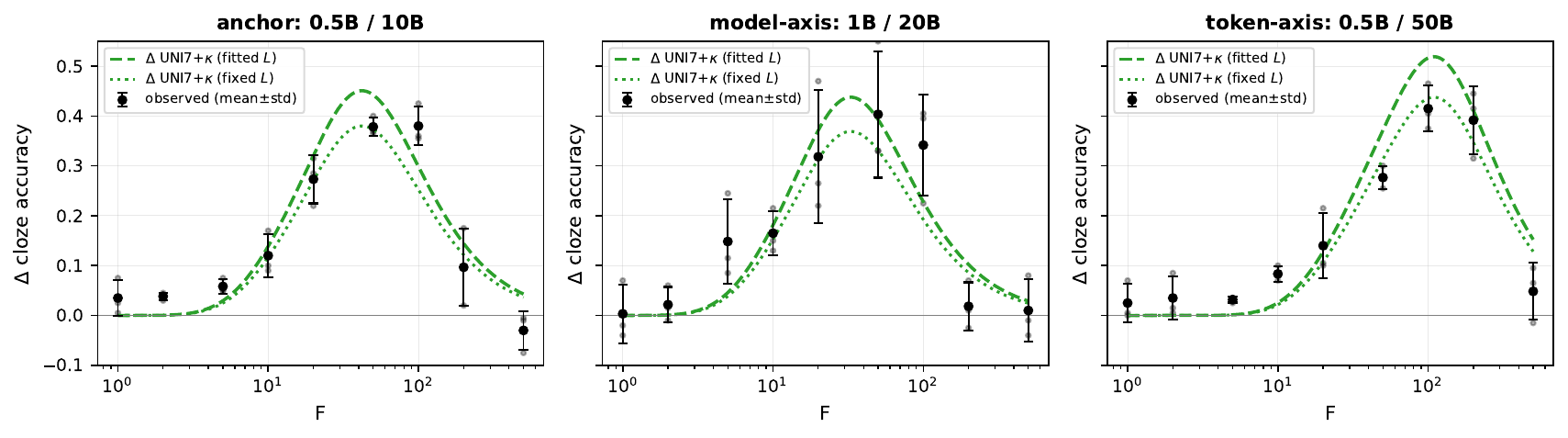}
\end{center}
\caption{Accuracy difference $\Delta = \text{co-injected} - \text{isolated}$ versus frequency $F$.
Points denote seed averages (faint dots: individual seeds).
Curves show predictions of the canonical fit (the frozen UNI7$+\kappa$ law of Section~\ref{sec:modeling}), with all parameters frozen ($\kappa = 0.58$).
Dotted curves fix the floor at $L = 0.25$ and stay on the raw accuracy scale of the points; dashed curves instead floor-correct co-injected and isolated accuracies by the fitted floor $L$, $(P-L)/(1-L)$, aligning both baselines at zero.}
\label{fig:iso-delta}
\end{figure}

Co-injection improves accuracy, and the gain $\Delta = \text{co-injected} - \text{isolated}$ is confined to the transition band (Figure~\ref{fig:iso-delta}).
The gain is near zero at both ends of the frequency range and peaks mid-transition.
The law predicts this shape without any parameter fitted to the isolated-injection data. With $\kappa$ frozen at its canonical-fit value, extrapolating the law to isolated corpora reduces the RMSE of $\Delta$ from $0.21$--$0.22$ (predicting $\Delta = 0$) to $0.04$--$0.07$.
Re-estimating $\kappa$ on the isolated data alone, with every other parameter of the law held at its canonical-fit value, recovers $0.57$, $0.62$, and $0.50$ across the three conditions, against the canonical-fit $0.58$ (accuracy curves and bootstrap intervals in Appendix~\ref{app:iso}).
A constant accuracy offset is unlikely to explain the gain, since it would predict the same nonzero gain at $F \le 2$ and at $F = 500$, where the observed gain is small.
A likely source of the gain is that all injected facts partially share passage parts, which a co-injected corpus repeats far more often than an isolated one (Appendix~\ref{app:templates}).

We also use these three conditions to measure how the distractor sampling rule affects the acquisition curve.
The within-group rule restores the $0.25$ baseline and lowers the observed ceiling.
The transition location shifts by at most $0.06$ decades, and the floor- and ceiling-normalized curves match within seed noise (Table~\ref{tab:protocol}, Appendix~\ref{app:iso}).
Therefore, the transition location, and hence the median acquisition frequency $F_{50}$ predicted by the law, appears largely insensitive to this evaluation choice.

\subsection{Extrapolation along the Model, Token, and Frequency Axes}
\label{sec:extrap}

\begin{figure}[t]
\begin{center}
\begin{minipage}[b]{0.495\linewidth}
\centering
\includegraphics[width=\linewidth]{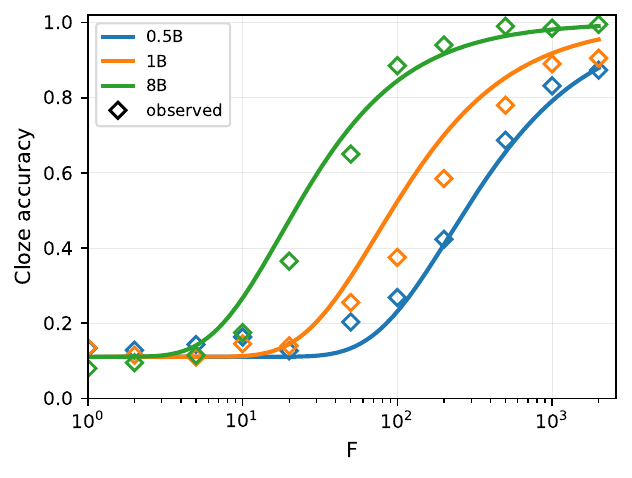}\\[2pt]
{\small (a) Token axis: $N=1$T}
\end{minipage}\hfill
\begin{minipage}[b]{0.495\linewidth}
\centering
\includegraphics[width=\linewidth]{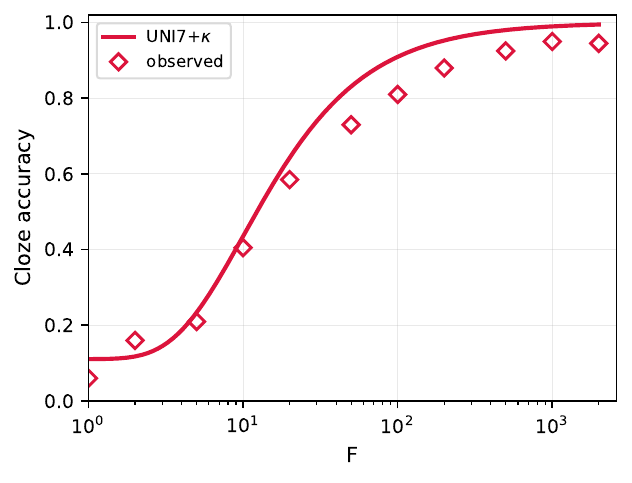}\\[2pt]
{\small (b) Model axis: $14$B}
\end{minipage}
\end{center}
\caption{Held-out tests of the scaling law using frozen parameters.
Diamonds show cloze accuracy; curves represent composition-corrected predictions (UNI7$+\kappa$, Table~\ref{tab:heldout}).
Both panels display extended runs including $F \in \{1{,}000, 2{,}000\}$.
(a)~Token axis: $1\text{T}$ tokens for $0.5\text{B}$ (averaged over $3$ seeds), $1\text{B}$, and $8\text{B}$ models. 
(b)~Model axis: $14\text{B}$ model at $200\text{B}$ tokens.}
\label{fig:extrap}
\end{figure}

To evaluate the scaling law through extrapolation, we freeze all fitted parameters before testing on held-out runs that extend each axis beyond the fitting region: a $14\text{B}$ model at $200\text{B}$ tokens, $1\text{T}$-token runs for $0.5\text{B}$, $1\text{B}$, and $8\text{B}$ models together with standard-composition $1$T controls at $0.5$B and $1$B, and cells at $F \in \{1{,}000, 2{,}000\}$.
The extended runs carry the two additional frequency groups, increasing the injected mass.
We apply the composition correction ($+\kappa$) of \Eqref{eq:location} to account for this increase in mass.
Figure~\ref{fig:extrap} plots the composition-corrected predictions against the observations along the token and model axes.
In Table~\ref{tab:heldout}, comparing the corrected ($+\kappa$) columns against the uncorrected columns isolates the out-of-sample co-injection effect for UNI7 and UNI5.

\begin{table}[t]
\caption{Held-out RMSE over the frequency cells of evaluation runs outside the fitting region.
FULL, UNI7, and UNI5 denote composition-free designs; $+\kappa$ columns append the fitted composition coefficient evaluated using each run's composition offset ($\Delta S = +600\text{K}$ passages for extended runs and $\Delta S = 0$ for the standard-composition controls, where the correction is inactive).
Token- and model-axis rows score $F \le 500$; frequency-axis rows score $F \in \{1{,}000, 2{,}000\}$.
All rows reflect a single training run except the extended $0.5\text{B}/1\text{T}$ rows (mean over $3$ seeds); the last row averages RMSE over the ten held-out conditions.}
\label{tab:heldout}
\begin{center}
\small
\setlength{\tabcolsep}{4pt}
\begin{tabular}{lcccccc}
\toprule
Held-out condition & FULL & FULL$+\kappa$ & UNI7 & UNI7$+\kappa$ & UNI5 & UNI5$+\kappa$ \\
\midrule
\multicolumn{7}{l}{\emph{Token axis ($N=1$T tokens, $F\le500$)}} \\
$0.5$B parameters & $0.142$ & $0.039$ & $0.159$ & $0.037$ & $0.071$ & $0.036$ \\
$1$B parameters   & $0.071$ & $0.077$ & $0.069$ & $0.072$ & $0.036$ & $0.061$ \\
$8$B parameters   & $0.046$ & $0.134$ & $0.047$ & $0.058$ & $0.063$ & $0.055$ \\
\midrule
\multicolumn{7}{l}{\emph{Token axis, standard composition ($N=1$T tokens, $F\le500$, $\Delta S = 0$)}} \\
$0.5$B parameters & $0.070$ & $0.070$ & $0.073$ & $0.073$ & $0.095$ & $0.096$ \\
$1$B parameters   & $0.055$ & $0.055$ & $0.058$ & $0.058$ & $0.093$ & $0.093$ \\
\midrule
\multicolumn{7}{l}{\emph{Model axis ($14$B parameters, $N=200$B, $F\le500$)}} \\
$14$B parameters  & $0.052$ & $0.121$ & $0.052$ & $0.065$ & $0.076$ & $0.147$ \\
\midrule
\multicolumn{7}{l}{\emph{Frequency axis ($F\in\{1{,}000,2{,}000\}$)}} \\
$14$B, $200$B     & $0.040$ & $0.047$ & $0.044$ & $0.045$ & $0.046$ & $0.048$ \\
$8$B, $1$T        & $0.012$ & $0.002$ & $0.011$ & $0.004$ & $0.014$ & $0.005$ \\
$1$B, $1$T        & $0.045$ & $0.042$ & $0.043$ & $0.041$ & $0.025$ & $0.036$ \\
$0.5$B, $1$T      & $0.193$ & $0.029$ & $0.240$ & $0.029$ & $0.074$ & $0.020$ \\
\midrule
Mean over conditions & $0.073$ & $0.062$ & $0.080$ & $\mathbf{0.048}$ & $0.059$ & $0.060$ \\
\bottomrule
\end{tabular}
\end{center}
\end{table}

\paragraph{Token-axis extrapolation (1$\text{T}$ tokens).}
For the reported law, the composition correction is required at $0.5\text{B}$, where the scored cells lie in the transition band ($0.037$ for UNI7$+\kappa$ against $0.159$ for UNI7; Table~\ref{tab:heldout}).
The standard-composition controls at $0.5$B and $1$B ($\Delta S = 0$) carry no extra frequency groups and thus leave the correction inactive, testing the token axis without it: UNI7$+\kappa$ predicts them to RMSE $0.073$ and $0.058$, against $0.096$ and $0.093$ for UNI5$+\kappa$.

\paragraph{Model-axis extrapolation ($14\text{B}$ model).}
The $14\text{B}$ model sits at $15$ tokens per parameter, below the $N/M \ge 20$ threshold of the fit, so this run also tests the low-ratio regime.
UNI7$+\kappa$ reaches an RMSE of $0.065$ over $F \le 500$, against $0.147$ for UNI5$+\kappa$.
This run is consistent with the design comparison on the withheld cells of Table~\ref{tab:modelsel}.
UNI7$+\kappa$ tends to predict accuracy too high in the upper half of the transition and near saturation, whereas it follows the lower half of the transition closely (Figure~\ref{fig:extrap}b).
This gap is comparable to the seed-to-seed variation of the fitting-region runs.

\paragraph{Frequency-axis extrapolation ($F \in \{1{,}000, 2{,}000\}$).}
At $F \in \{1{,}000, 2{,}000\}$, up to fourfold beyond the standard grid, predictions at $14\text{B}$ stay within the seed-to-seed variation measured in the fitting region.
With the composition correction, every frequency-axis row of Table~\ref{tab:heldout} has an RMSE of at most $0.05$, down from $0.24$ at $0.5\text{B}/1\text{T}$ without it.
The large errors of composition-free models concentrate at $0.5\text{B}/1\text{T}$.
This is the condition with the largest tokens-per-parameter ratio tested.

For the reported law, the largest condition-level RMSE in Table~\ref{tab:heldout} is $0.073$, or $7.3$ percentage points on the accuracy scale.
This aggregate measure is neither an upper bound on individual cell errors nor a confidence interval.

To illustrate the consequence for corpus planning, consider an $8$B/$1$T run with the extended composition and a target average forced-choice accuracy of $0.80$.
Nominal inversion gives $F=77.8$, about $78$ occurrences per fact.
Varying the assumed accuracy by $\pm 0.073$, from $0.727$ to $0.873$, gives $F=53.2$--$131.5$.
Using the upper endpoint as an allowance for overprediction therefore raises the allocation to about $132$ occurrences, a $69\%$ increase.
Note that this fit-specific sensitivity analysis is not a prediction interval or guarantee; its frequencies and multipliers may change substantially across settings.
Appendix~\ref{app:inverse} illustrates how an assumed accuracy error translates into an occurrence-frequency margin when the law is inverted for corpus planning.

\section{Conclusion}
\label{sec:conclusion}
We studied how many occurrences a fact needs for a model of a given size and token budget to recall it, using simple atomic facts and evaluating acquisition with a four-way forced-choice proxy task.
Across the measured regime, fact accuracy follows a Gompertz sigmoid in $\log_{10} F$ whose location parameter $b$ depends on model size and token budget only through the tokens-per-parameter ratio $N/M$, with a composition correction (UNI7$+\kappa$).
Beyond the fitting region, parameters fitted on runs of at most $500$B tokens and $8$B parameters and then frozen predict the large runs well on each axis tested.
Inverting the law converts a target average accuracy at a planned model size and token budget into the number of occurrences per fact.
If the law can be fitted on a small-scale sweep in a new setup and shown to extrapolate there, a developer could estimate the required occurrences at the planned scale without first running a target-scale model.

\paragraph{Limitations and future work.}
First, we have not thoroughly validated our fitting-and-extrapolation procedure under other architectures or corpora, where tokenization, background-corpus statistics, and training dynamics may alter acquisition curves.
The cross-architecture fits in Appendix~\ref{app:transfer} provide an initial check but retain FineWeb-Edu and the injected facts, so they neither test data-composition changes nor isolate architecture effects.
Related sigmoidal and power-law forms have yielded good fits across tasks and training setups~\citep{liew2026scaling,kaplan2020scaling,hoffmann2022training,ruan2024observational,owen2024how,smith2026predictable}.
Although we believe that these findings support the applicability of our approach to a broader range of model architectures and data compositions, further experiments on new corpora and training setups are needed to establish its scope.
Second, our evaluation relies on simplified atomic facts.
Each injected fact is an atomic (entity, relation, value) triple within a single short sentence, whereas real-world deployment content, such as policies, documentation, and procedures, typically spans longer, structured passages whose acquisition involves more than binding a single value to an entity.
Similarly, the entities of facts to be injected in practice, such as product names, are often not completely novel strings, and the effect of their partial matches with the base corpus is not investigated here. 
Extending this scaling law to such content and quantifying how its structure affects the required frequency are left for future work.
Third, as discussed in Section~\ref{sec:design-goal}, four-way forced choice is an incomplete test of factual recall, and verifying the law under other knowledge-extraction measures and manipulation tasks such as birth-year comparison (Appendix~\ref{app:manipulation}) therefore remains future work.

\bibliography{main}
\bibliographystyle{tmlr}

\appendix

\section{Isolated-Injection Controls: Additional Results}
\label{app:iso}

\begin{figure}[t]
\begin{center}
\includegraphics[width=\linewidth]{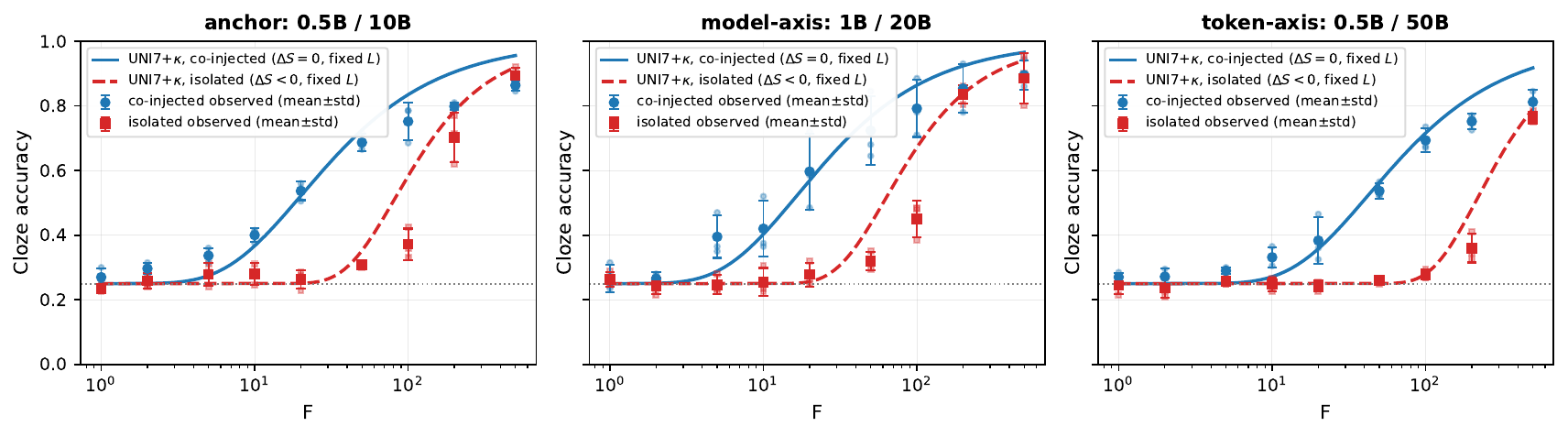}
\end{center}
\caption{Accuracy of co-injected (circles) versus isolated-injection (squares) runs with distractors drawn from the evaluated entity's own frequency group, across the three control conditions (left to right: anchor, model axis, token axis).
Error bars show standard deviation across three seeds. Curves represent fitted ($\Delta S = 0$, solid) and extrapolated ($\Delta S < 0$, dashed) laws, and the $0.25$ chance level (dotted).}
\label{fig:iso-acc}
\end{figure}

This appendix supplements the isolated-injection verification of Section~\ref{sec:isoctrl}.
Figure~\ref{fig:iso-acc} plots the accuracy curves underlying the gain analysis, comparing co-injected and isolated-injection runs at the three scale conditions against the fitted law evaluated at $\Delta S = 0$ and extrapolated to isolated corpora.
All accuracies in this appendix use distractors drawn only from the evaluated entity's own frequency group for both co-injected and isolated runs; the $0.25$ chance baseline therefore holds throughout, and the co-injected points are re-scorings of the main-grid runs, not their primary evaluation.
The frozen law fits the data closely, although observed transitions are slightly sharper above the midpoint than predicted.
Bootstrap 95\% confidence intervals for the condition-specific refits of $\kappa$ reported in Section~\ref{sec:isoctrl}, obtained by resampling the three seeds, are $0.54$--$0.64$, $0.48$--$0.73$, and $0.41$--$0.55$ (anchor, model-axis, and token-axis conditions, respectively).
The first two contain the canonical-fit value of $0.58$, and the third lies slightly below it.
An alternative model assuming a constant accuracy offset is unlikely to reproduce this shape, because it predicts a gain of the same size at every frequency, whereas the observed gain vanishes at both ends of the frequency range (Figure~\ref{fig:iso-delta}).
Table~\ref{tab:protocol} compares the same three co-injected runs under the main rule (distractors across frequency groups) and this appendix's within-group rule, quantifying how the evaluation rule shifts the measured curve (Section~\ref{sec:isoctrl}).

\begin{table}[t]
\caption{Effect of distractor sampling rule (across vs.\ within frequency groups) on acquisition curves for co-injected runs across three conditions (seed means).
The floor and ceiling columns are the observed accuracies at $F = 1$ and $F = 500$.
$F_{50}$ and $c$ come from a Gompertz fit with the floor fixed at $0.11$ (across) or $0.25$ (within).
The normalized deviation compares the two rules after rescaling each observed curve by its own floor and ceiling ($F \in [1, 500]$).}
\label{tab:protocol}
\begin{center}
\small
\setlength{\tabcolsep}{4pt}
\begin{tabular}{llcccccc}
\toprule
 & & & & & & \multicolumn{2}{c}{Normalized deviation} \\
\cmidrule(lr){7-8}
Condition & Distractors & floor & ceiling & $F_{50}$ & $c$ & max & RMSE \\
\midrule
\multirow{2}{*}{$0.5$B/$10$B (anchor)} & across groups & $0.08$ & $0.95$ & $34$ & $2.1$ & \multirow{2}{*}{$0.10$} & \multirow{2}{*}{$0.04$} \\
                              & within group  & $0.27$ & $0.86$ & $30$ & $1.4$ & & \\
\midrule
\multirow{2}{*}{$1$B/$20$B (model axis)} & across groups & $0.09$ & $0.94$ & $26$ & $2.1$ & \multirow{2}{*}{$0.10$} & \multirow{2}{*}{$0.05$} \\
                              & within group  & $0.27$ & $0.90$ & $24$ & $1.5$ & & \\
\midrule
\multirow{2}{*}{$0.5$B/$50$B (token axis)} & across groups & $0.09$ & $0.93$ & $55$ & $2.3$ & \multirow{2}{*}{$0.07$} & \multirow{2}{*}{$0.03$} \\
                              & within group  & $0.27$ & $0.81$ & $63$ & $1.5$ & & \\
\bottomrule
\end{tabular}
\end{center}
\end{table}

\section{A Minimal Fitting Sweep}
\label{app:minsweep}

To see how far the fitting sweep of Section~\ref{sec:design-exp} can be reduced, we refit the reported law (UNI7$+\kappa$) on a minimal sweep: the two smallest model sizes at roughly logarithmically spaced budgets ($0.5$B at $10$, $50$, $200$, and $500$B tokens and $1$B at $20$B and $500$B) plus the $0.5$B/$500$B extended run that identifies $\kappa$.
The fit uses seven training conditions, six of them under three seeds and the extended run under one, for a total of $19$ runs and $65$ estimation cells, with every detail of Section~\ref{sec:design-form} unchanged, and is frozen before being scored on the extended held-out runs of Table~\ref{tab:heldout}.
Note that the sweep must use two model sizes because with one size the sharpness coefficient $g_1$ is unidentified.

\begin{figure}[t]
\begin{center}
\begin{minipage}[b]{0.495\linewidth}
\centering
\includegraphics[width=\linewidth]{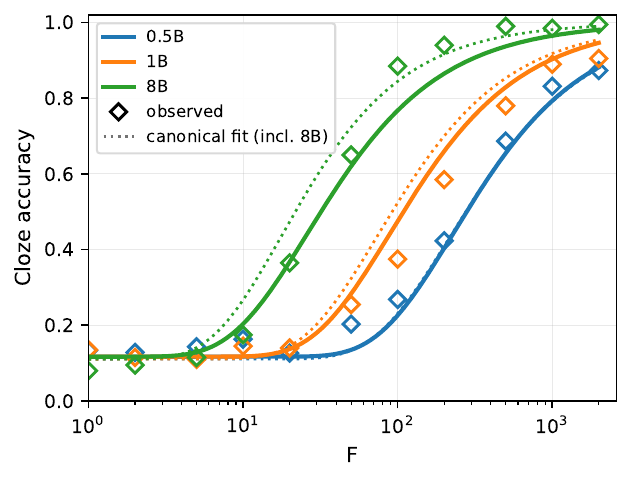}\\[2pt]
{\small (a) Token axis: $N=1$T}
\end{minipage}\hfill
\begin{minipage}[b]{0.495\linewidth}
\centering
\includegraphics[width=\linewidth]{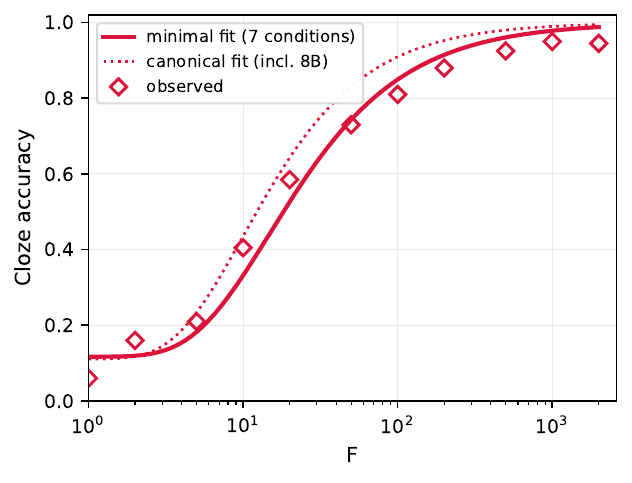}\\[2pt]
{\small (b) Model axis: $14$B}
\end{minipage}
\end{center}
\caption{Composition-corrected predictions from the minimal seven-condition sweep (solid curves; Appendix~\ref{app:minsweep}), which never saw these runs or any $8$B cell, against the canonical fit (dotted) and the observations (diamonds), as in Figure~\ref{fig:extrap}.
Both panels display extended runs ($\Delta S = +600$K passages) including $F \in \{1{,}000, 2{,}000\}$.}
\label{fig:minsweep}
\end{figure}

Table~\ref{tab:minsweep} and Figure~\ref{fig:minsweep} show the frozen predictions.
Every held-out row is predicted to within $0.054$, comparable to the canonical fit on the same rows.
Dropping the extended run as well, and estimating $\kappa$ instead from the isolated-injection controls of Section~\ref{sec:isoctrl} with the other parameters of this reduced fit held fixed, changes every entry of the table by less than $0.01$.
The sweep costs about $27$K H100-hours at three seeds, roughly $60\%$ of a single $8$B/$1$T run ($44$K GPU-hours, Appendix~\ref{app:budget}), so estimating the occurrence frequency required at the target scale costs less than a single target-scale run.

\begin{table}[t]
\caption{Held-out RMSE of the canonical fit and of the minimal seven-condition sweep of Appendix~\ref{app:minsweep} (both UNI7$+\kappa$, parameters frozen; rows as in the extended runs of Table~\ref{tab:heldout}).
The minimal sweep fits $0.5$B--$1$B runs only, so the $8$B and $14$B conditions are pure extrapolation for it.}
\label{tab:minsweep}
\begin{center}
\small
\setlength{\tabcolsep}{5pt}
\begin{tabular}{lcc}
\toprule
Held-out condition & Canonical fit & Minimal sweep (7 conditions) \\
\midrule
\multicolumn{3}{l}{\emph{Token axis ($N=1$T tokens, $F\le500$)}} \\
$0.5$B parameters & $0.037$ & $0.035$ \\
$1$B parameters   & $0.072$ & $0.047$ \\
$8$B parameters   & $0.058$ & $0.054$ \\
\midrule
\multicolumn{3}{l}{\emph{Model axis ($14$B parameters, $N=200$B, $F\le500$)}} \\
$14$B parameters  & $0.065$ & $0.046$ \\
\midrule
\multicolumn{3}{l}{\emph{Frequency axis ($F\in\{1{,}000,2{,}000\}$)}} \\
$14$B, $200$B     & $0.045$ & $0.037$ \\
$8$B, $1$T        & $0.004$ & $0.017$ \\
$1$B, $1$T        & $0.041$ & $0.031$ \\
$0.5$B, $1$T      & $0.029$ & $0.028$ \\
\bottomrule
\end{tabular}
\end{center}
\end{table}

\section{In-Sample Information Criteria}
\label{app:modelsel}

While Section~\ref{sec:modeling} selects the location design using held-out cells, Table~\ref{tab:modelsel_ic} reports in-sample fit criteria for completeness.
These in-sample criteria must be interpreted cautiously.
Because entities within a cell share a model, corpus, and random seed, seed-to-seed standard deviation ($\pm0.05$ to $\pm0.10$) exceeds standard binomial sampling noise ($0.035$).
Seed-level variation of this size is expected, since initialization and data order each change the model outputs in a detectable way even when the corpus and architecture are held fixed \citep{suzuki2025natural}.
The effective number of independent observations is therefore closer to the number of cells than to the number of entities, making in-sample likelihood ratios and information criteria anti-conservative.

In-sample metrics agree with held-out evaluation that UNI5 performs worse than UNI7.
However, they favor FULL, which nominally outperforms UNI7 in sample ($\Delta\text{AIC} = -22$, $\Delta\text{BIC} = -13$) but has a severe error on withheld cells ($0.239$ vs.\ $0.036$ for UNI7; Table~\ref{tab:modelsel}).

\begin{table}[h]
\caption{In-sample fit comparison of the three location designs across $117$ estimation cells. $\Delta\text{AIC}$ and $\Delta\text{BIC}$ are reported relative to FULL.}
\label{tab:modelsel_ic}
\begin{center}
\begin{tabular}{lcccc}
\toprule
Design & Free parameters & NLL & $\Delta$AIC & $\Delta$BIC \\
\midrule
FULL & 8 & $31{,}407$ & $0$     & $0$     \\
UNI7 & 7 & $31{,}419$ & $+22.1$ & $+12.9$ \\
UNI5 & 5 & $31{,}519$ & $+217$  & $+190$  \\
\bottomrule
\end{tabular}
\end{center}
\end{table}

\section{Link Function Choice}
\label{app:link}

While scaling studies commonly use a symmetric logistic link to model capability or recall as a sigmoid of log-frequency \citep{owen2024how,ruan2024observational,smith2026predictable}, we adopt an asymmetric Gompertz link.
Here, we evaluate how much this link choice affects our law under identical estimation conditions:
\begin{equation}
\label{eq:link-alt}
P = L+(1-L)\exp\!\left(-\,b\,e^{-c\log_{10}F}\right)
\qquad\text{vs.}\qquad
P = L+\frac{1-L}{1+b\,e^{-c\log_{10}F}}
\quad\text{(logistic)}.
\end{equation}
The logistic link is symmetric about its midpoint, whereas the Gompertz link is asymmetric, leaving the floor quickly and approaching the ceiling slowly at a single-exponential rate.

In sample, the asymmetric link fits better for every design (Table~\ref{tab:link}), with the logistic link raising RMSE by $0.004$ to $0.006$ and understating the floor by about $0.02$.
The negative log-likelihood and $\Delta\text{AIC}$ are listed for completeness only.
As discussed in Appendix~\ref{app:modelsel}, entity-level judgments within a cell are not independent, so these in-sample criteria overstate the evidence and are not used to choose the link.
The residuals show where the logistic link misfits.
It does not fully capture the fast early rise from the floor, under-predicting around $F \approx 10$, over-predicting through mid-transition ($F \approx 50$ to $100$), and under-predicting near the ceiling ($F \ge 200$).
In accuracy terms, the added RMSE is an order of magnitude below seed-to-seed variation, so both links describe the acquisition curve well.

Out of sample, both links perform nearly identically on standard control and held-out runs (Table~\ref{tab:link_heldout}), with RMSE differences within $0.01$.
A fit on all $0.5$B and $1$B cells retains the same ordering, with Gompertz ahead both in sample and on the unseen $8$B grid (Table~\ref{tab:link_small}), again by margins of this size.
The composition coefficient $\kappa$ also stays stable across links.

In summary, the logistic link also describes the acquisition curve adequately, so the substantive findings do not depend on the link choice.
We adopt the Gompertz link because it removes the systematic residual pattern and the floor bias and performs equally well or slightly better out of sample.

\begin{table}[t]
\caption{In-sample link ablation (Gompertz vs.\ logistic) across three location designs ($117$ estimation cells).
$\Delta\text{AIC}$ is reported relative to the adopted Gompertz link for each design.
Average rows show unweighted means across designs.}
\label{tab:link}
\begin{center}
\small
\begin{tabular}{llcclcl}
\toprule
Link & Design & Free parameters & NLL & $\Delta$AIC & RMSE & $L$ \\
\midrule
Gompertz & FULL & $8$ & $31{,}407$ & --        & $0.024$ & $0.111$ \\
(adopted) & UNI7 & $7$ & $31{,}419$ & --     & $0.026$ & $0.111$ \\
        & UNI5 & $5$ & $31{,}519$ & --        & $0.036$ & $0.110$ \\
\cmidrule(lr){2-7}
        & \emph{average over designs} & -- & $31{,}448$ & -- & $0.029$ & $0.110$ \\
\midrule
logistic & FULL & $8$ & $31{,}489$ & $+164.6$ & $0.030$ & $0.088$ \\
         & UNI7 & $7$ & $31{,}503$ & $+167.2$ & $0.031$ & $0.088$ \\
         & UNI5 & $5$ & $31{,}601$ & $+165.2$ & $0.040$ & $0.087$ \\
\cmidrule(lr){2-7}
         & \emph{average over designs} & -- & $31{,}531$ & $+165.7$ & $0.034$ & $0.088$ \\
\bottomrule
\end{tabular}
\end{center}
\end{table}

\begin{table}[t]
\caption{Out-of-sample link ablation (Gompertz vs.\ logistic) across location designs, reported as cell RMSE ($F \le 500$) using composition-free forms.
Token-axis rows are the standard-composition $1$T controls of Table~\ref{tab:heldout} ($\Delta S = 0$); the $14$B row is the extended run of Table~\ref{tab:heldout}, scored without composition correction as in its composition-free columns.
Averages reflect unweighted means across conditions.}
\label{tab:link_heldout}
\begin{center}
\small
\begin{tabular}{lcccccc}
\toprule
 & \multicolumn{2}{c}{FULL} & \multicolumn{2}{c}{UNI7} & \multicolumn{2}{c}{UNI5} \\
\cmidrule(lr){2-3}\cmidrule(lr){4-5}\cmidrule(lr){6-7}
 & Gompertz & logistic & Gompertz & logistic & Gompertz & logistic \\
\midrule
\multicolumn{7}{l}{\emph{Token axis (standard composition, $N=1$T, $F\le500$)}} \\
$0.5$B parameters & $0.070$ & $0.076$ & $0.073$ & $0.079$ & $0.095$ & $0.099$ \\
$1$B parameters   & $0.055$ & $0.054$ & $0.058$ & $0.057$ & $0.093$ & $0.092$ \\
\midrule
\multicolumn{7}{l}{\emph{Model axis ($14$B parameters, $N=200$B, $F\le500$)}} \\
$14$B parameters  & $0.052$ & $0.057$ & $0.052$ & $0.057$ & $0.076$ & $0.073$ \\
\midrule
\emph{average over conditions} & $0.059$ & $0.062$ & $0.061$ & $0.064$ & $0.088$ & $0.088$ \\
\bottomrule
\end{tabular}
\end{center}
\end{table}

\begin{table}[t]
\caption{Link ablation (Gompertz vs.\ logistic) evaluated by RMSE using the UNI7$+\kappa$ model.
The reduced fitting region is estimated on all $0.5$B and $1$B cells ($110$ cells, a superset of the minimal sweep of Appendix~\ref{app:minsweep}) and compared against the full region.}
\label{tab:link_small}
\begin{center}
\small
\setlength{\tabcolsep}{5pt}
\begin{tabular}{lcccc}
\toprule
 & \multicolumn{2}{c}{reduced region (smaller models)} & \multicolumn{2}{c}{full region} \\
\cmidrule(lr){2-3}\cmidrule(lr){4-5}
Evaluation block & Gompertz & logistic & Gompertz & logistic \\
\midrule
estimation cells (in-sample)      & $0.025$ & $0.030$ & $0.025$ & $0.031$ \\
$8$B grid, $54$ cells             & $0.044$ & $0.054$ & $0.032$ & $0.038$ \\
$1$B model, $10$B tokens (withheld), $9$ cells & $0.023$ & $0.030$ & $0.029$ & $0.033$ \\
\midrule
\multicolumn{5}{l}{\emph{Token axis (extended composition, $N=1$T, $F\le500$)}} \\
$0.5$B parameters  & $0.038$ & $0.044$ & $0.037$ & $0.043$ \\
$1$B parameters    & $0.059$ & $0.050$ & $0.072$ & $0.063$ \\
$8$B parameters    & $0.045$ & $0.044$ & $0.058$ & $0.049$ \\
\midrule
\multicolumn{5}{l}{\emph{Token-axis standard-composition controls ($N=1$T, $F\le500$)}} \\
$0.5$B parameters  & $0.073$ & $0.078$ & $0.073$ & $0.079$ \\
$1$B parameters    & $0.046$ & $0.047$ & $0.058$ & $0.057$ \\
\midrule
\multicolumn{5}{l}{\emph{Model axis ($14$B parameters, $N=200$B, $F\le500$)}} \\
$14$B parameters   & $0.045$ & $0.053$ & $0.065$ & $0.064$ \\
\midrule
frequency axis ($F\in\{1{,}000,2{,}000\}$) & $0.037$ & $0.045$ & $0.030$ & $0.047$ \\
\bottomrule
\end{tabular}
\end{center}
\end{table}

\section{Inverting the Law}
\label{app:inverse}

All three location designs share the link of \Eqref{eq:link} and the sharpness law of \Eqref{eq:sharpness}, and differ only in the location term $\log b$ (Section~\ref{sec:design-form}).

Inverting \Eqref{eq:link} yields the frequency $F_y$ required to reach a floor-corrected accuracy target $y = (P - L)/(1 - L)$, $0 < y < 1$:
\begin{equation}
\label{eq:app-fq}
F_y = 10^{\left[\log b - \log\log(1/y)\right]/c},
\end{equation}
where $b$ and $c$ are evaluated at the planned model size $M$, token budget $N$, and composition offset $\Delta S$ of the target corpus.
A target on raw accuracy $P^\ast$ converts to $y = (P^\ast - L)/(1 - L)$ and is attainable only for $L < P^\ast < 1$.
Setting $y = 0.5$ recovers the median acquisition frequency $F_{50}$, and the ratio $F_{0.8}/F_{0.2} \approx 10^{2/c}$ gives the width of the transition band.

\begingroup
\paragraph{Sensitivity of the inverted frequency to accuracy error.}
To complement the example in Section~\ref{sec:extrap}, Table~\ref{tab:inverse-sensitivity} evaluates the same $8$B/$1$T condition with the extended composition under the frozen canonical UNI7$+\kappa$ fit.
Each row applies a hypothetical additive perturbation $\delta$ to the target raw accuracy $P^\ast=0.80$, while holding all fitted parameters and the corpus composition fixed.

\begin{table}[ht]
\caption{Sensitivity of the inferred occurrence frequency to hypothetical accuracy error for an $8$B/$1$T run with the extended composition and $P^\ast=0.80$.
The last column is the upper-endpoint frequency divided by the nominal frequency $F(P^\ast)=77.8$.}
\label{tab:inverse-sensitivity}
\begin{center}
\small
\begin{tabular}{ccccc}
\toprule
$\delta$ & $F(P^\ast-\delta)$ & $F(P^\ast)$ & $F(P^\ast+\delta)$ & Upper/nominal \\
\midrule
$0.010$ & $73.4$ & $77.8$ & $82.7$  & $1.06$ \\
$0.050$ & $59.3$ & $77.8$ & $108.8$ & $1.40$ \\
$0.073$ & $53.2$ & $77.8$ & $131.5$ & $1.69$ \\
$0.100$ & $47.1$ & $77.8$ & $171.8$ & $2.21$ \\
\bottomrule
\end{tabular}
\end{center}
\end{table}

The upper frequency column gives a one-sided planning allowance under a hypothetical additive overprediction of $\delta$.
The margin depends strongly on the target: at $P^\ast=0.90$, the same $\delta=0.073$ changes the upper estimate from a nominal $F=171.8$ to $F=706.1$, or $4.11$ times nominal, because the curve is flatter near saturation.
These are illustrative sensitivity calculations, not confidence or prediction intervals or guarantees of attaining the target accuracy.
The inferred frequencies and sensitivity multipliers are specific to this fit and operating condition and can change substantially under different model, corpus, or evaluation settings.
\endgroup

Differentiating $\log_{10}F_{50}$ with respect to $\log_{10}(N/M)$ at fixed $M$ defines the effective scaling exponent $\gamma = c^{-1}\,\partial \log b/\partial \log_{10}(N/M)$.
For the unified-ratio designs it takes the closed form
\begin{equation}
\label{eq:app-gamma}
\gamma\!\left(\frac{N}{M}, M;\, \Delta S\right) = \frac{\alpha + b_r\,\sigma(u)}{c},
\qquad u = \log_{10}\frac{N}{M} - t_r - \kappa\,\log_{10}\!\left(1 + \frac{\Delta S}{S_{\mathrm{std}}}\right),
\end{equation}
where $\sigma(u) = 1/(1 + e^{-u})$, and $b_r = 0$ for UNI5.
The exponent is thus not a fitted constant but a derived quantity that varies with $N/M$.
Because $\alpha, b_r \ge 0$, it is nonnegative, so the required frequency never decreases as the tokens-per-parameter ratio grows at fixed model size.

\section{Construction of Injected Passages}
\label{app:templates}

Each occurrence of a fact is a short document composed of four interchangeable parts.
These are a lead-in phrase (nine options or none, \textit{e.g.}, ``Records indicate that''), a phrasing of the entity name (four options, \textit{e.g.}, ``the individual known as $\langle$name$\rangle$''), a relation frame that binds the name to the value (twenty per relation), and a trailing sentence (seven options or none, \textit{e.g.}, ``This fact is part of their public record.'').
Their combinations yield $10 \times 4 \times 20 \times 8 = 6{,}400$ distinct surface forms per relation.
The forms are arranged in a fixed pseudo-random order, and a fact with $F$ occurrences uses the first $F$ forms of this order, one per occurrence, so that no two of its occurrences share a surface form.
The order is shared by all entities of a relation and by all content seeds, so the facts of a group differ only in the entity name and the value.
Consequently, the $k$-th form of a relation appears once for every fact of that relation with $F \ge k$, so in a co-injected corpus the forms carrying a rare fact are also seen with many other entities.
An isolated corpus contains a single frequency group, so these forms are seen far less often, which may explain the co-injection gain of Section~\ref{sec:isoctrl}.
All parts are drawn from fixed lists rather than generated for each occurrence.

\begingroup
\section{Additional Analysis of Base-Corpus Overlap}
\label{app:corpus-overlap}

This appendix characterizes lexical and structural overlap using the same entities and base corpus as the $10$B-token runs used in the scaling-law fits.

Table~\ref{tab:target-tokenization} reports Qwen3 tokenization lengths without special tokens or a leading-space variant.

\begin{table}[b]
\caption{Token lengths of target strings under plain Qwen3 tokenization (no special tokens and no leading-space variant).}
\label{tab:target-tokenization}
\begin{center}
\small
\begin{tabular}{lrr}
\toprule
Target string & Median tokens & Range \\
\midrule
Full person name & $8$ & $5$--$11$ \\
City value       & $4$ & $2$--$6$ \\
Employer value   & $5$ & $3$--$7$ \\
Birth-year value & $4$ & $4$ \\
\bottomrule
\end{tabular}
\end{center}
\end{table}

Tokenizing the complete person names and attribute values, together with their whitespace-delimited components, yields $2{,}297$ distinct token IDs under both plain and leading-space tokenization.
All $2{,}297$ occur at least once in the tokenized base corpus, with an unweighted median base-corpus count of $36{,}429$ per token ID.
This statement concerns token IDs rather than complete names or values: synthetic strings reuse existing token representations but need not themselves be attested in the base corpus; token counts are not natural-entity frequencies.

For phrasing overlap, we replace names and values with placeholders and extract three-to-five-word $n$-grams that do not cross a placeholder.
Table~\ref{tab:relation-enrichment} gives three examples, for which after-injection counts combine full base-corpus scans with injection-passage occurrences; it is not an overall overlap estimate.

\begin{table}[t]
\caption{Relation patterns before and after injection.
After counts are base-corpus plus injection-passage occurrences, and the ratio is their after/before count ratio.}
\label{tab:relation-enrichment}
\begin{center}
\small
\setlength{\tabcolsep}{4pt}
\begin{tabular}{@{}llrrr@{}}
\toprule
Relation & Pattern & Before & After & Frequency ratio \\
\midrule
City of birth & \texttt{the birthplace of} & $14{,}496$ & $20{,}191$ & $1.39$ \\
Employer & \texttt{the workplace of} & $628$ & $4{,}983$ & $7.93$ \\
Year of birth & \texttt{birth year of} & $317$ & $5{,}993$ & $18.91$ \\
\bottomrule
\end{tabular}
\end{center}
\end{table}

\paragraph{Pre- and post-injection token distributions.}
At the smallest, $10$B-token setting, we compare normalized Qwen3 token-ID frequencies in the base corpus before and after adding the injected passages.
The two unigram distributions have total-variation distance $0.000361$ and share the same observed token IDs (Figure~\ref{fig:injection-distribution}).
Nevertheless, the changes are localized: among the $2{,}251$ token IDs occurring anywhere in the injected passages, $6$ at least double their normalized frequency, and none increases fivefold or more.

\begin{figure}[t]
\begin{center}
\includegraphics[width=\linewidth]{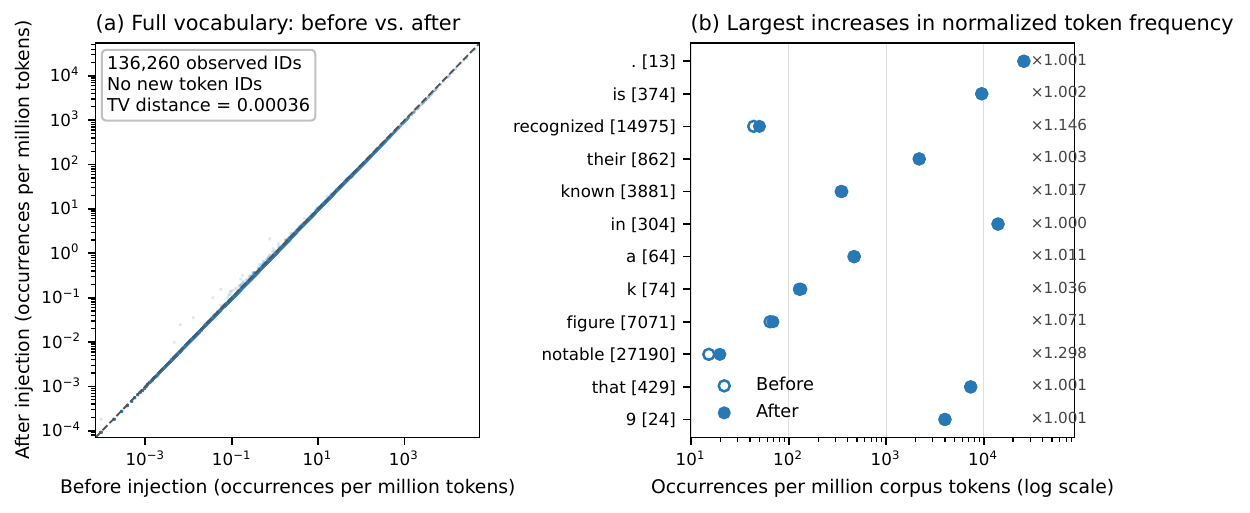}
\end{center}
\caption{Unigram token frequencies before and after injection.
(a) Each point is an observed token ID; the dashed diagonal denotes unchanged normalized frequency.
(b) The twelve token IDs with the largest absolute increases in normalized frequency, measured as occurrences per million tokens rather than raw token counts. The total corpus size differs before and after injection; multipliers show after/before frequency ratios.}
\label{fig:injection-distribution}
\end{figure}

We do not exhaustively enumerate or exclude natural facts involving these relations.
These distributional analyses do not identify effects on internal representations, background-corpus learning, or training dynamics more broadly.
For the target learning outcome considered here, co-injection effects on acquisition are measured using isolated-injection controls (Section~\ref{sec:isoctrl}).
Evaluating other effects of injection remains future work.

\endgroup

\section{Model and Training Configurations}
\label{app:models}

Table~\ref{tab:models} details the architecture of the four model sizes, spanning $0.3$B to $13.2$B non-embedding parameters.
All models share a head size of $128$, grouped-query attention over the KV heads listed in the table, the Qwen3 tokenizer (vocabulary $151{,}936$), a training sequence length of $2{,}048$ tokens (maximum position $32{,}768$, rotary position embeddings with base $10^6$), RMSNorm with $\epsilon = 10^{-6}$ together with QK layer normalization, SwiGLU activations, untied input/output embeddings, and no dropout or linear biases.
All runs train in bf16 with AdamW ($\beta_1 = 0.9$, $\beta_2 = 0.95$, $\epsilon = 10^{-8}$, weight decay $0.1$, gradient clipping $1.0$) under a warmup-stable-decay schedule, with linear warmup over the first $2\%$ of training, a hold at the peak rate, and decay proportional to 1 minus the square root of progress over the final $20\%$ down to one tenth of the peak.
The two smaller models train at a peak learning rate of $3\times10^{-4}$ with a global batch of $512$ sequences, and the two larger ones at $2\times10^{-4}$ with a global batch of $1{,}024$ sequences; every other setting is shared.
With sequences of $2{,}048$ tokens, these batches correspond to about $1.05$M and $2.10$M tokens per optimization step, respectively.

\begin{table}[h]
\caption{Architecture of the four model sizes.
$M$ is the non-embedding parameter count used as the model-size axis of the scaling law; the total column additionally counts the untied input and output embedding matrices.
Model names are nominal, counting only the output embedding matrix on top of the non-embedding count $M$ ($0.54$B, $1.16$B, $8.2$B, and $14.0$B).}
\label{tab:models}
\begin{center}
\small
\begin{tabular}{l c c c c c c c}
\toprule
 & & & & & & \multicolumn{2}{c}{Parameters} \\
\cmidrule(lr){7-8}
Model & Layers & Hidden & FFN & Heads & KV heads & Non-emb.\ ($M$) & Total \\
\midrule
$0.5$B & 12 & 1{,}536 & 4{,}096  & 12 & 4 & 302M    & 769M \\
$1$B   & 18 & 2{,}048 & 5{,}632  & 16 & 8 & 849M    & $1.47$B \\
$8$B   & 36 & 4{,}096 & 13{,}824 & 32 & 8 & $7.6$B  & $8.87$B \\
$14$B  & 40 & 5{,}120 & 17{,}408 & 40 & 8 & $13.2$B & $14.77$B \\
\bottomrule
\end{tabular}
\end{center}
\end{table}

\begingroup
\section{Cross-Architecture Fits to Llama and Gemma}
\label{app:transfer}

The main experiments establish extrapolation within one model and corpus setup.
This section takes a first step toward assessing whether the functional form itself is tied to that setup.
We compare the Gompertz and logistic links on Llama~3 and Gemma~3 architectures, asking whether each link can describe knowledge acquisition with architecture-specific coefficients.
The motivation is to test whether the functional family could be useful beyond our main architecture, rather than to assume that coefficients fitted to it would transfer unchanged.

\paragraph{Models and training.}
Both models are trained from random initialization with their native tokenizers on the same synthetic facts and FineWeb-Edu as in the main experiments with $10$B tokens.
The Llama~3-style configuration~\citep{grattafiori2024llama} has 12 layers, hidden size 2{,}048, FFN size 8{,}192, 32 query heads, eight KV heads, and head dimension 64.
The Gemma~3 text-only configuration~\citep{team2025gemma} has 26 layers, hidden size 1{,}152, FFN size 6{,}912, four query heads, one KV head, and head dimension 256.
Their native vocabularies contain 128{,}256 and 262{,}144 tokens, respectively, and both configurations tie their input and output embeddings.
They have $729.9$M and $697.9$M non-embedding parameters, respectively, and $992.5$M and $999.9$M unique parameters in total.

The models train in bf16 with AdamW ($\beta_1=0.9$, $\beta_2=0.95$, $\epsilon=10^{-8}$, weight decay $0.1$, and gradient clipping $1.0$) under a warmup-stable-decay schedule, with linear warmup over the first $2\%$ of training, a hold at the peak rate, and decay proportional to 1 minus the square root of progress over the final $20\%$ down to one tenth of the peak.
Both models train at a peak learning rate of $3\times10^{-4}$ with a global batch of $512$ sequences.
With sequences of $2{,}048$ tokens, this batch corresponds to about $1.05$M tokens per optimization step.
There is one run per architecture at this single token budget, rather than a sweep over model sizes, token budgets, or training seeds.

\paragraph{Fit protocol.}
We use the same cloze accuracy as in the main experiments, ranking candidates by their summed answer log-probability.
For each model, we fit the Gompertz and logistic forms in \Eqref{eq:link-alt} independently to the observations.
Each fit has its own free parameters $(L,\log b,c)$ and no parameters are shared between architectures or links.

\begin{table}[t]
\caption{In-sample RMSE of fits to cloze accuracy at the $10$B-token budget.
The last row is the mean of the two architecture-level RMSE values.}
\label{tab:transfer}
\begin{center}
\small
\begin{tabular}{lcc}
\toprule
Model & Gompertz & Logistic \\
\midrule
Llama 3 & $\mathbf{0.0263}$ & $0.0338$ \\
Gemma 3 & $0.0198$          & $\mathbf{0.0193}$ \\
\midrule
Mean over models & $\mathbf{0.0230}$ & $0.0266$ \\
\bottomrule
\end{tabular}
\end{center}
\end{table}

\begin{figure}[t]
\begin{center}
\includegraphics[width=\linewidth]{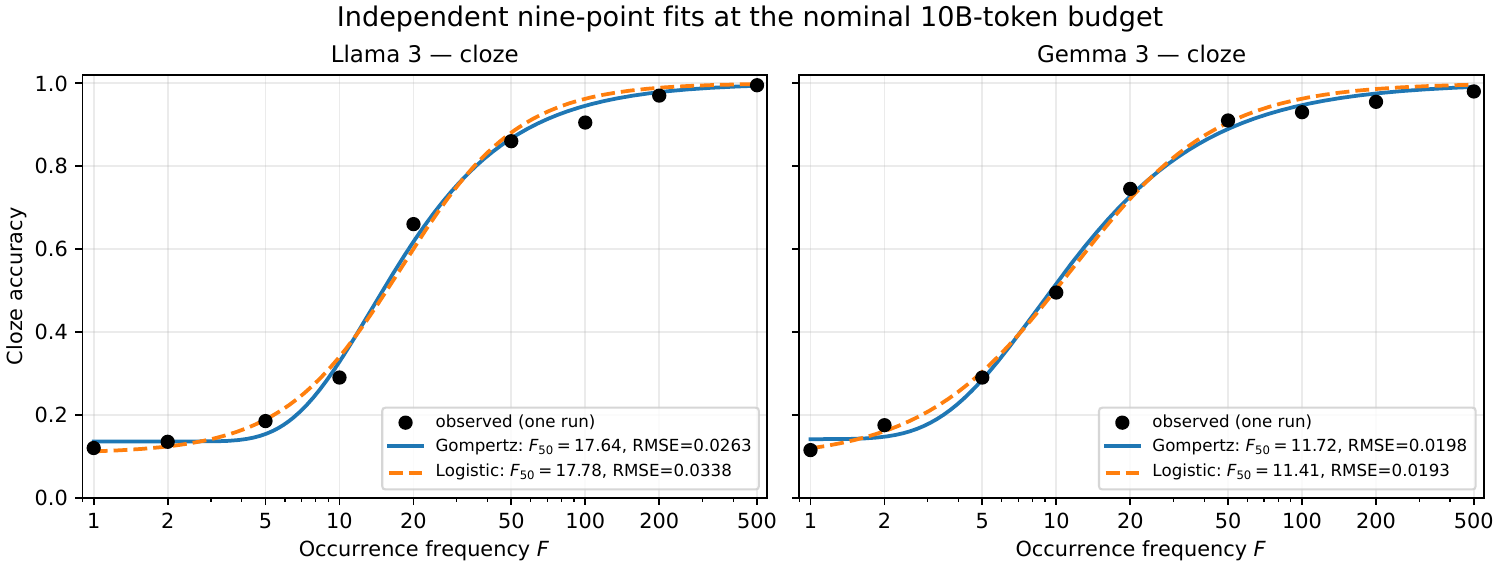}
\end{center}
\caption{Independent Gompertz and logistic fits to cloze accuracy for Llama~3 (left) and Gemma~3 (right).
Black points correspond to the nine frequencies, solid blue curves are Gompertz fits, and dashed orange curves are logistic fits.
The reported $F_{50}$ is the floor-corrected median, and all RMSE values are in-sample over the nine points shown.}
\label{fig:transfer}
\end{figure}

\paragraph{Results.}
Figure~\ref{fig:transfer} shows that both links track the acquisition curves closely across the two architectures.
Every model--link combination has an RMSE between $0.0193$ and $0.0338$ (Table~\ref{tab:transfer}).
Gompertz shows a lower RMSE for Llama~3 ($0.0263$ versus $0.0338$), and a comparable RMSE for Gemma~3 ($0.0198$ versus $0.0193$).
These cross-architecture results therefore support the possibility that a floor-plus-sigmoid family can be reused across architectures, with Gompertz performing slightly better on average and logistic remaining a competitive alternative.
Note that they do not establish coefficient transfer or extrapolation in model size and token budget, since architecture, tokenizer, and model size vary together and only one run at one budget is available per family.

\endgroup

\begingroup
\section{Forced-Choice Evaluation with Different Candidate-Set Sizes}
\label{app:candidates}

To examine whether the acquisition law depends on using four candidate answers, we rescore the pretrained checkpoints with $K \in \{4,10,20,30\}$ candidates, comprising the correct answer and $K-1$ unique same-typed distractors drawn as nested prefixes of a shared ordered list.
The evaluation covers the standard grid of three model sizes, six token budgets, nine occurrence frequencies, and three content seeds.

Using the forced-choice accuracies, we fit the seven-parameter UNI7 law of Section~\ref{sec:design-form} separately for each candidate-set size.
As in the main analysis, each fit uses the $117$ cells with $N/M \ge 20$, leaving $45$ cells from five entire model-size/token-budget conditions withheld.
Figure~\ref{fig:candidate-scaling} displays $K \in \{4,10,20,30\}$.

\begin{figure}[t]
\begin{center}
\includegraphics[width=\linewidth]{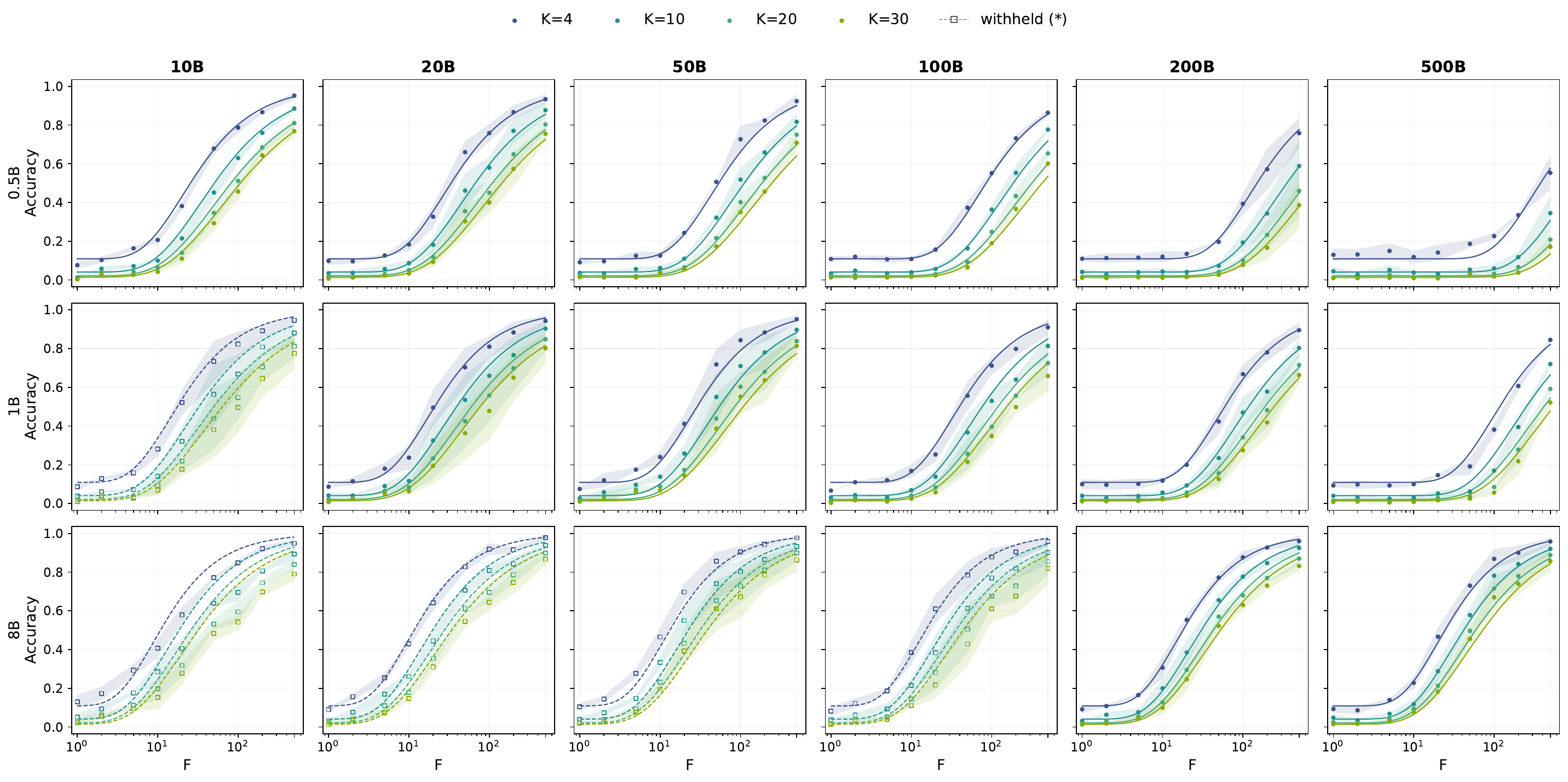}
\end{center}
\caption{Forced-choice accuracy and global UNI7 predictions for $K \in \{4,10,20,30\}$ on the standard grid.
Rows correspond to model size and columns to token budget; points and bands show three-seed means and standard deviations.
For each $K$, UNI7 is fitted jointly to the $117$ cells with $N/M \ge 20$.
Solid curves and filled circles denote estimation conditions; dashed curves and open squares denote the five withheld conditions ($1$B/$10$B and $8$B at $10$B, $20$B, $50$B, and $100$B), totaling $45$ cells per $K$.}
\label{fig:candidate-scaling}
\end{figure}

Larger candidate sets reduce absolute accuracy and shift acquisition toward higher frequencies.
Across these candidate counts, the estimation RMSE remains between $0.0257$ and $0.0273$, indicating comparable in-fit adequacy of the UNI7 family.
The withheld-cell RMSE rises from $0.0361$ at $K=4$ to $0.0670$ at $K=30$, with the largest residuals concentrated in the undertrained $8$B conditions.
Figure~\ref{fig:candidate-fit-rmse} provides the corresponding errors by model-size/token-budget condition.

\begin{figure}[t]
\begin{center}
\includegraphics[width=\linewidth]{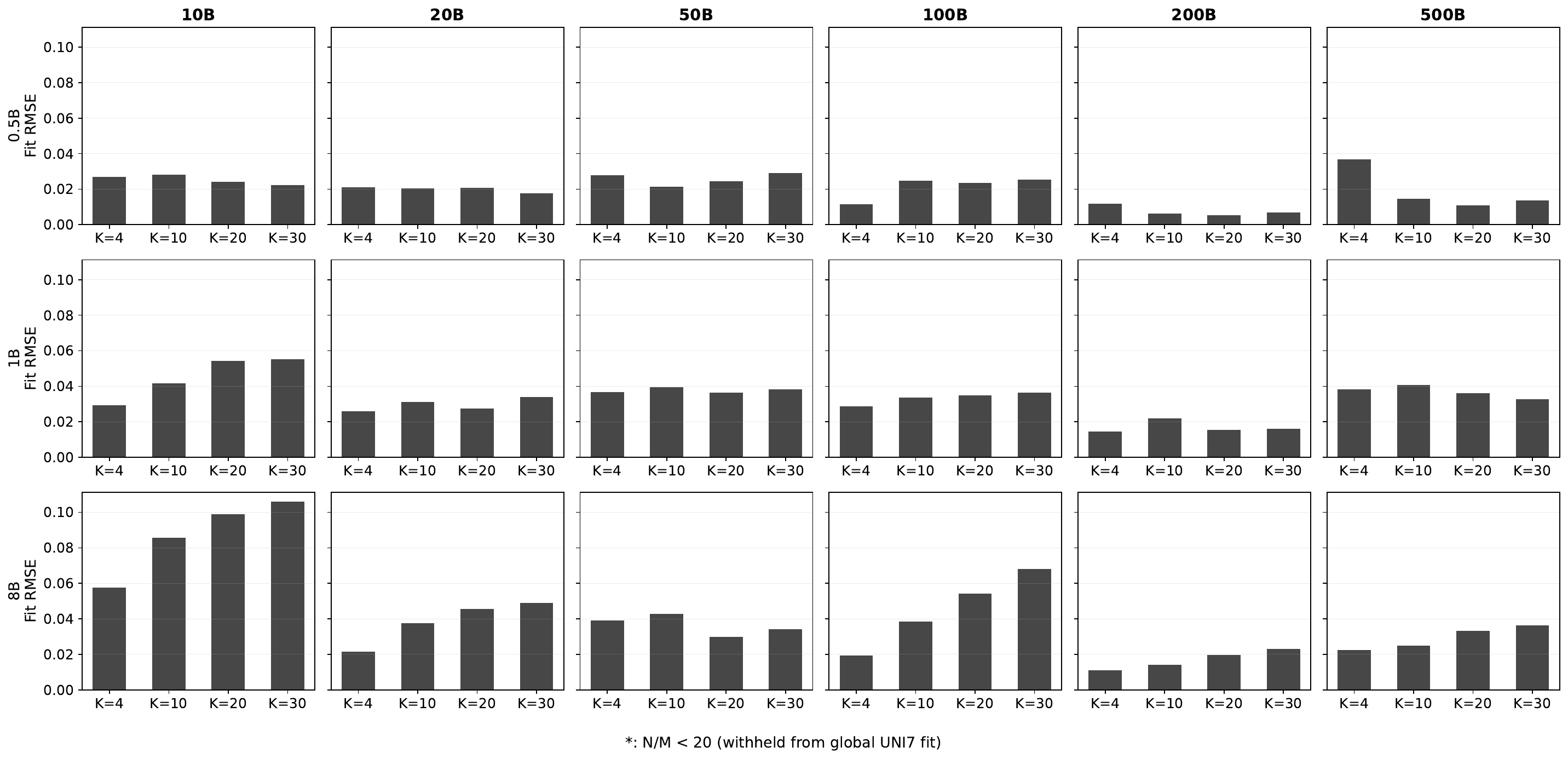}
\end{center}
\caption{RMSE by model-size/token-budget condition between the observed accuracies and the global UNI7 predictions in Figure~\ref{fig:candidate-scaling}, computed over nine three-seed mean frequency cells per bar.
RMSE over fitting cells / RMSE over withheld cells is $0.0259/0.0361$ for $K=4$, $0.0265/0.0525$ for $K=10$, $0.0257/0.0611$ for $K=20$, and $0.0273/0.0670$ for $K=30$.
The $1$B/$10$B and $8$B/$10$B, $20$B, $50$B, and $100$B panels are entirely withheld from fitting.}
\label{fig:candidate-fit-rmse}
\end{figure}

Throughout the tested candidate counts, observed accuracy broadly rises with $F$.
The resulting fitted laws also retain the main qualitative dependencies on training scale: larger models shift $F_{50}$ toward lower frequencies at each token budget, and larger token budgets shift it toward higher frequencies at fixed model size.
The global UNI7 family therefore remains usable at least through $K=30$ when recalibrated separately for each $K$.
For the post-SFT exact-match metric introduced in Appendix~\ref{app:sft-generation}, $K=4$ also gives the highest Pearson correlation with observed forced-choice accuracy among these candidate counts ($r \simeq 0.978$), while Spearman correlations remain high for all four ($\rho \ge 0.948$).
Together with the fits above, these results make conventional four-way evaluation a reasonable choice for the main analysis, while showing that the global fitting protocol also applies beyond four candidates.

\endgroup

\begingroup
\section{Sensitivity of Forced-Choice Accuracy to Prompt Templates}
\label{app:template-sensitivity}

This appendix examines whether the forced-choice results themselves depend on the wording of the evaluation prompt.
We therefore rescore nine runs at $0.5$B/$10$B, $1$B/$20$B, and $0.5$B/$50$B, with three content seeds per condition, keeping the checkpoints, facts, and candidate answers fixed while changing only the cloze template.
Variant 0 (v0) is the canonical evaluation prompt used in the main experiments, and v1--v3 are additional paraphrases whose templates have no word 4-gram in common with any training-template surface form.
Table~\ref{tab:template-prompts} lists all prompt variants.

\begin{table}[t]
\caption{Actual cloze templates indexed by variant type and relation.
The $\langle$name$\rangle$ placeholder is replaced by the evaluated entity.}
\label{tab:template-prompts}
\begin{center}
\small
\begin{tabularx}{\linewidth}{@{}lXXX@{}}
\toprule
Type & City of birth & Employer & Year of birth \\
\midrule
v0 (canonical) &
``The city in which $\langle$name$\rangle$ was born is'' &
``The organization that employs $\langle$name$\rangle$ is'' &
``The year in which $\langle$name$\rangle$ was born is'' \\
\midrule
v1 &
``The birth city of $\langle$name$\rangle$ is'' &
``The employer listed for $\langle$name$\rangle$ is'' &
``$\langle$name$\rangle$ first saw the light of day in'' \\
\midrule
v2 &
``In interviews, $\langle$name$\rangle$ has described growing up in'' &
``$\langle$name$\rangle$ earns a salary from'' &
``The calendar year of $\langle$name$\rangle$'s birth was'' \\
\midrule
v3 &
``The city $\langle$name$\rangle$ calls their hometown is'' &
``Professionally, $\langle$name$\rangle$ spends their days at'' &
``Asked when they were born, $\langle$name$\rangle$ gives the year'' \\
\bottomrule
\end{tabularx}
\end{center}
\end{table}

\begin{figure}[t]
\begin{center}
\includegraphics[width=\linewidth]{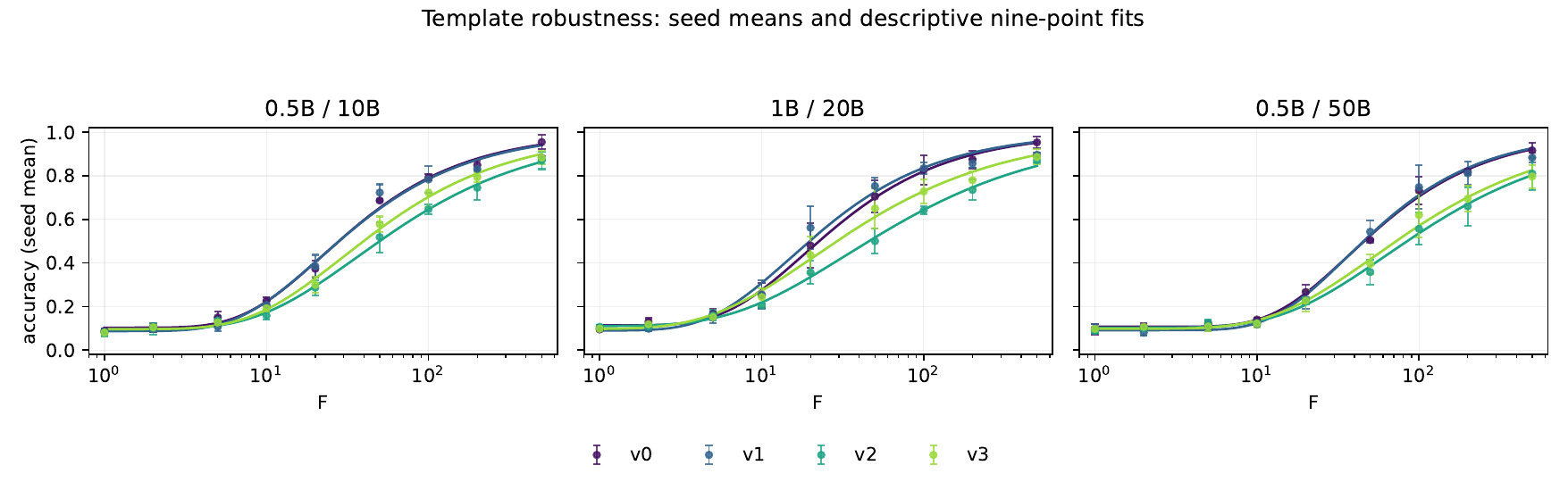}
\end{center}
\caption{Forced-choice accuracy under four cloze variants.
Points and error bars show three-seed means and standard deviations, and curves are independent nine-point descriptive Gompertz fits, not refits of the global scaling law.
Changing the prompt wording shifts both the accuracy curves and their transition locations.}
\label{fig:template-sensitivity}
\end{figure}

For each condition and variant, we average accuracy across the three seeds and fit a separate descriptive Gompertz curve with free $L$, $b$, and $c$ to the nine frequency points with $F \le 500$.
All 12 fits converge with RMSE between $0.013$ and $0.038$, and every $F_{50}$ estimate lies within the observed frequency range $[1,500]$.
Table~\ref{tab:template-robustness} quantifies the transition shifts seen in Figure~\ref{fig:template-sensitivity}.

\begin{table}[t]
\caption{Descriptive $F_{50}$ estimates under alternative cloze templates, from independent nine-point Gompertz fits to three-seed mean accuracy.
The v0 template is the canonical evaluation prompt; v1--v3 are additional variants.}
\label{tab:template-robustness}
\begin{center}
\small
\begin{tabular}{lcccc}
\toprule
Condition & v0 (canonical) & v1 & v2 & v3 \\
\midrule
$0.5$B/$10$B & $33.6$ & $32.8$ & $61.7$ & $48.3$ \\
$1$B/$20$B   & $27.8$ & $23.2$ & $60.9$ & $36.5$ \\
$0.5$B/$50$B & $55.1$ & $52.8$ & $107.4$ & $90.2$ \\
\bottomrule
\end{tabular}
\end{center}
\end{table}

Changing the template therefore changes both the measured accuracy and the inferred acquisition transition, rather than merely relabeling a shared curve.
In particular, v2 yields a larger $F_{50}$ than the canonical v0 prompt in all three conditions.
We therefore treat the measured curves and transition locations as properties of this evaluation protocol, not as template-independent quantities.

\endgroup

\begingroup
\section{Generative Extraction after Entity-Disjoint QA Fine-Tuning}
\label{app:sft-generation}

Forced-choice accuracy provides a controlled measure of recognition among stated alternatives, but it does not establish that an acquired fact can also be extracted without candidate answers.
Generative exact match addresses this complementary question, but its interpretation for models trained from scratch is complicated by their lack of instruction tuning: failure to produce the expected answer span can reflect unfamiliarity with the QA format rather than absence of the underlying knowledge \citep{allen2023physics}.
Following \cite{allen2023physics}, we therefore introduce a common QA interface through entity-disjoint supervised fine-tuning (SFT) and evaluate exact match on target QA pairs excluded from that additional training.
This reduces the influence of prompt-format unfamiliarity on the extraction evaluation.
The SFT results are auxiliary to the original pretrained models, and we do not refit the scaling law or any of its parameters to them.

For each of the three content seeds, we freeze $4{,}500$ test prompt--answer pairs before fine-tuning.
Test prompts use the canonical evaluation template (v0 in Table~\ref{tab:template-prompts}), and the analyses below use the $900$ pairs from the nine standard-grid frequency groups ($100$ entities per group).
Separate entities from injection cells with $F \ge 100$ provide $1{,}920$ training questions and $480$ format-development questions, with no entity or full-triple overlap among training, development, and test sets.
The underlying test facts occur during pretraining, but their target QA pairs are reserved for final evaluation and excluded from both SFT and development.
A pilot on the development set selects the $1{,}920$-question training size, which is then fixed for all $54$ standard-grid runs (three model sizes, six token budgets, and three content seeds).
We use LoRA with rank $16$ and $\alpha=32$ on the query, key, value, and output projections, a completion-only loss, two epochs, and a learning rate of $2\times10^{-4}$.
The pretrained (base) models and their post-SFT adapters are evaluated on identical test items using zero-shot greedy completion and case-sensitive exact match after normalizing whitespace and sentence-final punctuation.

Figure~\ref{fig:sft-correlation} compares observed forced-choice accuracy with post-SFT exact match for $K \in \{4,10,20,30\}$ on the same held-out test entities.
Each panel contains $162$ standard-grid conditions (three model sizes, six token budgets, and nine occurrence frequencies); each point is a condition mean over three seeds and $100$ held-out test entities per seed.
For $K=4,10,20,30$, respectively, the Pearson correlations are $r=0.978,0.973,0.956,0.944$, and the Spearman correlations are $\rho=0.948,0.967,0.971,0.968$.
Thus, observed recognition before SFT and candidate-free extraction after SFT remain strongly associated across all four candidate counts, with $K=4$ giving the highest Pearson correlation.
Since exact match is held fixed across panels, the points also move farther from the $y=x$ reference as $K$ increases: the RMS difference between the two metrics is $0.123$, $0.152$, $0.212$, and $0.246$ for $K=4,10,20,30$, respectively.
Together, these observations make conventional four-way evaluation a reasonable common reference for the main analysis, while larger candidate-set sizes serve as robustness checks.

\begin{figure}[t]
\begin{center}
\includegraphics[width=\linewidth]{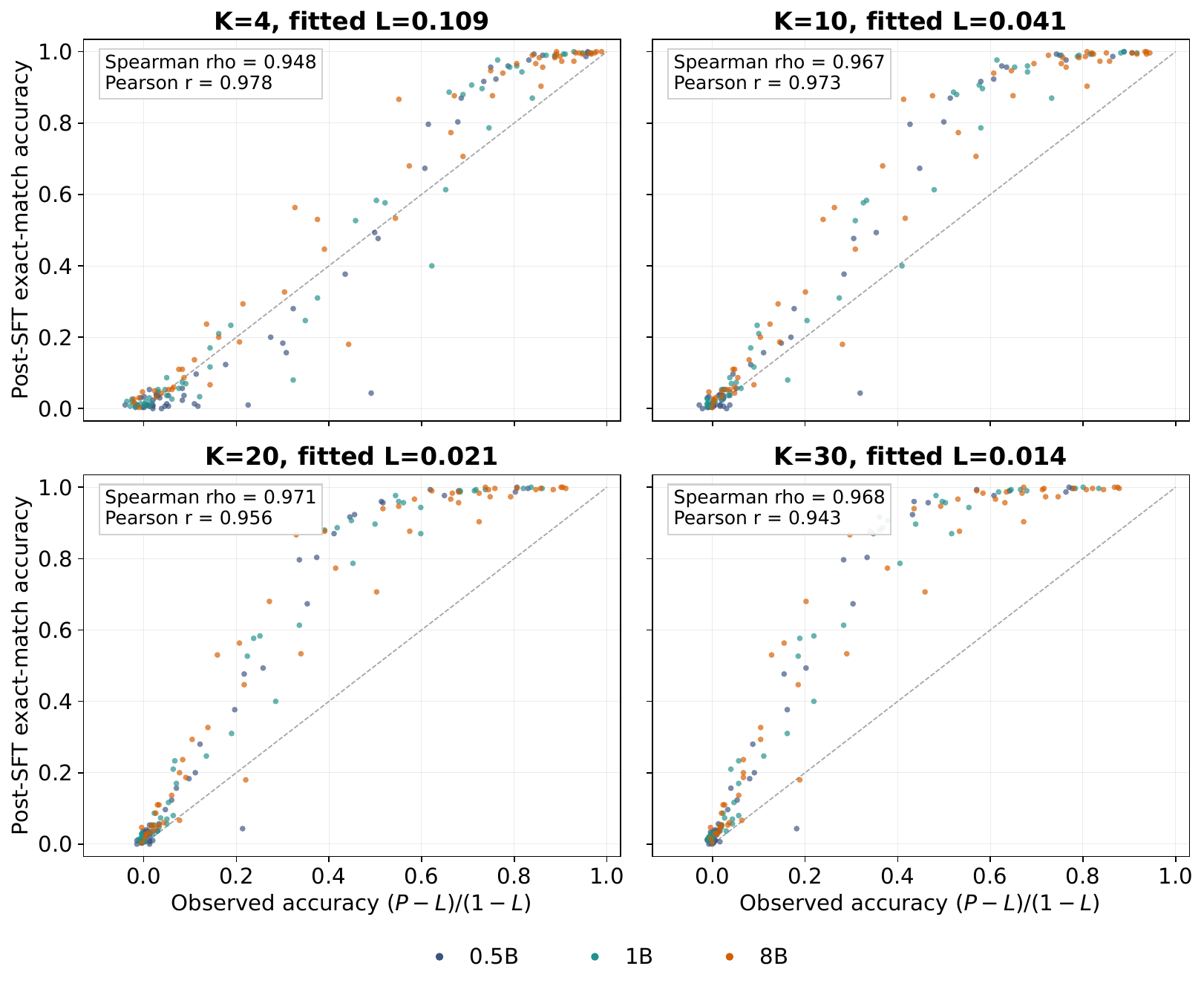}
\end{center}
\caption{Observed variable-$K$ forced-choice accuracy after floor correction, $(P-L_K)/(1-L_K)$, versus post-SFT candidate-free exact-match accuracy on the same held-out entity--relation pairs.
Here $P$ is the observed forced-choice accuracy and $L$ is its fitted floor, reported in the panel titles.
Each panel shows $162$ standard-grid condition means over three seeds and $100$ test entities per seed, with colors indicating model size.
The SFT outcomes are identical across panels; only the candidate-set size used for forced-choice scoring changes.
Correlations are descriptive across condition means, and the dashed $y=x$ line is a visual reference rather than a fitted relationship.}
\label{fig:sft-correlation}
\end{figure}

Table~\ref{tab:sft-generation} shows that SFT improves average candidate-free exact match throughout the standard grid.
The run-level mean over the nine frequency conditions improves in all $54$ runs.
Figure~\ref{fig:sft-exact-frequency} plots exact match against $F$ over the standard grid.
After SFT, exact match rises sigmoidally in $\log_{10}F$, shifts toward higher $F$ with larger token budgets and toward lower $F$ with larger models, and differs from forced choice mainly in its near-zero floor; at $0.5$B/$500$B it remains near zero up to $F=500$.
Before SFT, exact match also increases with $F$ but stays at or below $0.33$ in every cell.

\begin{figure}[t]
\begin{center}
\includegraphics[width=\linewidth]{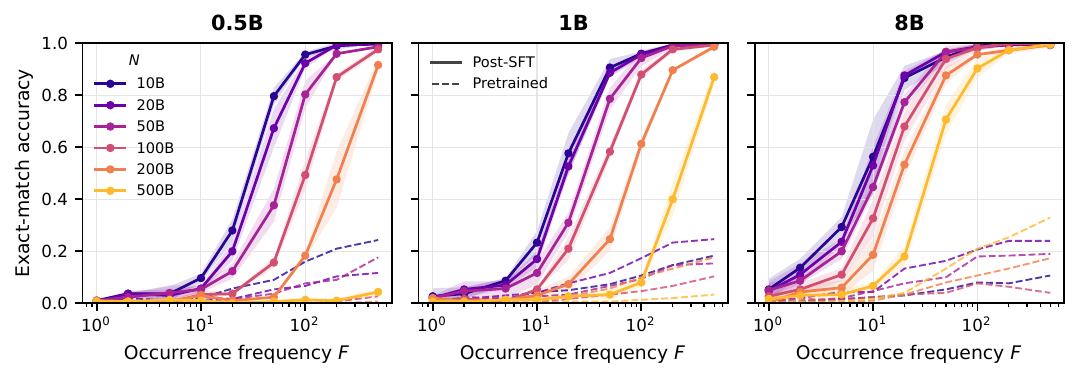}
\end{center}
\caption{Candidate-free exact match as a function of the occurrence frequency $F$ over the standard grid, evaluated on the held-out test items of Table~\ref{tab:sft-generation}.
Solid lines show post-SFT models (bands: standard deviation over three seeds) and dashed lines show the pretrained models before SFT.
Points are observed three-seed means.}
\label{fig:sft-exact-frequency}
\end{figure}
Together with the correlations above, we believe that this supports retaining forced-choice accuracy as the main measure of knowledge acquired during pretraining while using post-SFT exact match as a complementary measure of extraction through a common QA interface.

\begin{table}[t]
\caption{Candidate-free exact-match accuracy from zero-shot greedy generation before and after entity-disjoint QA-SFT, averaged over the nine frequency conditions and all standard-grid runs for each model size ($18$ runs per model size).
The pretrained (base) model and the post-SFT model are evaluated on the same held-out test items without in-context examples.}
\label{tab:sft-generation}
\begin{center}
\small
\begin{tabular}{lcc}
\toprule
Model size & Pretrained model & Post-SFT model \\
\midrule
$0.5$B & $0.0312$ & $0.2933$ \\
$1$B   & $0.0560$ & $0.4041$ \\
$8$B   & $0.0772$ & $0.5693$ \\
\bottomrule
\end{tabular}
\end{center}
\end{table}

\endgroup

\begingroup
\section{Auxiliary Evaluation of Birth-Year Comparison}
\label{app:manipulation}

To test whether models can answer questions involving two injected facts, rather than recognize or generate each fact separately, we evaluate which of two pseudo-word entities was born earlier, following \cite{allen2023manipulation}.
This auxiliary birth-year comparison task is important for delimiting the scope of our claims about knowledge acquisition for individual facts.

\paragraph{Protocol.}
Within each frequency group, we pair entities with different birth years.
Each pair uses one of four comparison prompts in both name orders, with the earlier-born entity's full name as the target.
We compare three model types: pretrained base models, their entity-disjoint QA-SFT adapters (Appendix~\ref{app:sft-generation}), and separate adapters trained for birth-year comparison.
The comparison-specific adapters use the same LoRA configuration and completion-only objective as Appendix~\ref{app:sft-generation}, but are trained on $2{,}000$ comparison prompt--completion examples for two epochs.
Their training and development entities are mutually disjoint and excluded from the final test; hyperparameters are selected using comparison-development results for seed $1$ only.

We evaluate answers in three ways.
For earlier-born name exact match, an output is correct only if it exactly matches the earlier-born entity's full name; for either-name exact match, it is sufficient to match either listed full name.
Likelihood accuracy compares the summed log-probabilities of the two full names and selects the entity with the higher score (chance level $0.5$).
All accuracy values are averaged over the two name orders.
To isolate comparison from failures to generate the individual years, we use each QA-SFT adapter as a probe for knowledge acquired in its underlying pretraining run and retain only the pairs for which it generates both birth years exactly correctly with the single-entity QA prompt.
We apply this same QA-SFT-selected subset to all three model types rather than filtering each model's outputs independently.
The three-model comparison evaluates these common subsets on $27$ shared training conditions per model type: three model sizes at budgets of $10$B, $50$B, and $500$B tokens, with three seeds each.

\paragraph{Results.}
Table~\ref{tab:manipulation-models} compares all three model types on the same QA-SFT-selected pairs using the exact-match and likelihood metrics defined above.
Across the shared conditions, $1{,}700$ of the $4{,}320$ pairs satisfy this selection rule.
Comparison-specific SFT raises either-name exact-match accuracy to $0.9950$, but earlier-born name exact-match accuracy is only $0.4493$.
Among its errors, $99.1\%$ arise from selecting the other listed candidate.
Likelihood accuracy is also close to chance ($0.4527$), suggesting that comparison-specific SFT learns the response format without reliably using the verified birth years for comparison.

\begin{table}[t]
\caption{Comparison across model types on the same QA-SFT-selected pairs under the same shared training conditions (three model sizes, budgets of $10$B, $50$B, and $500$B tokens, and three seeds).}
\label{tab:manipulation-models}
\begin{center}
\small
\setlength{\tabcolsep}{3.5pt}
\begin{tabular}{@{}lccc@{}}
\toprule
Model & Either name & Earlier-born name  & Likelihood accuracy \\
\midrule
Pretrained base & $0.0047$ & $0.0011$ & $0.5384$ \\
QA-SFT & $0.0169$ & $0.0095$ & $0.5363$ \\
Birth-year comparison SFT & $0.9950$ & $0.4493$ & $0.4527$ \\
\bottomrule
\end{tabular}
\end{center}
\end{table}

Generating a learned fact is not the same as using it to compare entities.
\cite{allen2023manipulation} distinguish retrieval from comparison and show that comparison can be more difficult than retrieval.
Our results are consistent with this interpretation: generating individual birth years and using them to select the earlier-born entity are separate evaluation targets.
Modeling such comparisons is therefore a separate task from modeling individual-fact acquisition.

\endgroup

\section{Computational Budget}
\label{app:budget}

We report the compute consumed by the main experiments in GPU-hours, defined as the number of allocated GPUs multiplied by the training wall-clock time, estimated for each run from its measured average step time, its iteration count, and its GPU allocation as recorded in the training logs.
We use Megatron-LM~\citep{shoeybi2019megatron} for these runs, and the reported compute is measured on this training setup.
These runs execute on a single cluster of DGX nodes, each carrying eight NVIDIA H100 (80\,GB) GPUs; depending on model size and token budget, training runs are allocated between 8 and 256 GPUs.
Table~\ref{tab:budget} lists the GPU-hours of a single training run at each combination of model size and token budget, averaged over the runs at that condition.

\begin{table}[h]
\caption{Training compute per run of the main experiments, in H100 GPU-hours estimated from the measured per-iteration step times and rounded to two significant figures.
Each cell gives the cost of one training run at that condition (averaged over its seeds).}
\label{tab:budget}
\begin{center}
\begin{tabular}{lrrrr}
\toprule
Token budget & \multicolumn{1}{c}{$0.5$B} & \multicolumn{1}{c}{$1$B} & \multicolumn{1}{c}{$8$B} & \multicolumn{1}{c}{$14$B} \\
\midrule
$10$B  & $39$      & $75$      & $330$      & --         \\
$20$B  & $79$      & $150$     & $670$      & --         \\
$50$B  & $200$     & $390$     & $1{,}700$  & --         \\
$100$B & $410$     & $800$     & $3{,}600$  & --         \\
$200$B & $820$     & $1{,}700$ & $7{,}600$  & $13{,}000$ \\
$500$B & $2{,}300$ & $4{,}800$ & $19{,}000$ & --         \\
$1$T   & $4{,}900$ & $9{,}700$ & $44{,}000$ & --         \\
\bottomrule
\end{tabular}
\end{center}
\end{table}

\end{document}